%% file: main.tex
\documentclass[10pt]{article}
\usepackage[preprint]{tmlr}   

\usepackage{microtype}
\usepackage{booktabs}
\usepackage{amsmath,amssymb,mathtools,amsthm}
\usepackage{bm}
\usepackage{xspace}
\usepackage{enumitem}
\usepackage{url}
\usepackage{placeins}
\usepackage{algorithm}
\usepackage{algpseudocode}
\usepackage[hidelinks]{hyperref}
\usepackage{cleveref}
\usepackage{graphicx}
\usepackage{caption}

\DeclareRobustCommand{\method}{\texorpdfstring{M$^3$\xspace}{M3}}
\newcommand{\methodfull}{Missing-aware Matrix Multiplication}
\newcommand{\E}{\mathbb{E}}
\newcommand{\Pp}{\mathbb{P}}
\newcommand{\R}{\mathbb{R}}

\DeclareMathOperator{\Cov}{Cov}
\DeclareMathOperator{\MSE}{MSE}

\DeclareMathOperator{\clip}{clip}

\theoremstyle{plain}
\newtheorem{theorem}{Theorem}[section]
\newtheorem{proposition}[theorem]{Proposition}
\theoremstyle{definition}
\newtheorem{assumption}[theorem]{Assumption}
\theoremstyle{remark}

\title{Beyond Imputation: Rethinking Matrix Multiplication under Missing Data}
\author{
    \name Long Tuan Vo \email long-tuan.vo@telecom-paris.fr \\
    \addr LTCI, Télécom Paris, Institut Polytechnique de Paris, France
    \AND
    \name Huy Son Nguyen \email H.S.Nguyen@tudelft.nl \\
    \addr Multimedia Computing Group, Delft University of Technology, The Netherlands
    \AND
    \name Mehwish Alam \email mehwish.alam@telecom-paris.fr \\
    \addr LTCI, Télécom Paris, Institut Polytechnique de Paris, France
}
\begin{document}
\maketitle

\begin{abstract}
When either operand of a matrix product is incomplete, estimating the missing entries of both operands is one way to recover the product. We introduce \methodfull{} (\method{}), which estimates the realized product directly by conditioning each multiplicative contribution on the factors observed at that coordinate. A pair-local Gaussian working model gives closed forms for all four observation patterns. Marginal moments use all observed entries of the relevant row or column, while cross-factor covariance is estimated from their overlap and shrunk for stability. The resulting plug-in operator has $O(rds)$ computational complexity for an $r\times d$ by $d\times s$ product. We characterize the oracle as the minimum mean-squared error estimator given the observed row--column pair and quantify its gain from conditioning on observed values. Extensive experiments compare \method{} with 15 imputation-based and task-specific baselines across direct multiplication, Gram and PCA recovery, cross-view spectral recovery, and item recommendation. \method{} achieves the lowest mean error in 18 of 20 direct-product settings, 19 of 20 PCA settings, and 15 of 16 cross-view spectral recovery settings. At $70\%$ missingness, it reduces direct-product errors by approximately $19$--$26\%$ relative to the strongest competing methods across five distributions.\footnote{Generative AI tools, including OpenAI Codex, were used to assist with language editing, literature search, and code debugging. All AI-assisted work was independently reviewed and verified by the authors. The authors take full responsibility for the correctness and content of the paper.}
\end{abstract}

\section{Introduction}
\label{sec:introduction}
Matrix multiplication is a primitive operation underlying machine learning. Gram and covariance matrices, similarity calculations, linear projections, principal-component methods, and cross-view models all reduce to products of the form:
\begin{equation}
\mathbf C=\mathbf A\mathbf B,
\qquad
C_{ij}=\sum_{k=1}^{d}A_{ik}B_{kj}.
\label{eq:intro-product}
\end{equation}
Here, $\mathbf A\in\R^{r\times d}$ and $\mathbf B\in\R^{d\times s}$. When either operand is incomplete, however, the usual operator cannot be applied without first deciding how missing factors should contribute to the sum. Existing approaches largely follow two directions:

\textbf{Impute then compute.} This conventional pipeline reconstructs the missing entries and applies the ordinary product. It covers a wide range of imputation methods, from simple approaches~\citep{acuna2004treatment,zhang2012nearest} to more sophisticated methods~\citep{deng2024multiple,vo2026pica,yoon2018gain,mattei2019miwae}. This strategy can be effective for a single incomplete matrix, especially when a suitable imputation method is readily available, and the reconstructed data can be reused for subsequent analyses. However, imputation can introduce substantial computational overhead, particularly for large matrices or complex imputation models~\citep{jager2021benchmark}. In addition, imputation inaccuracies can propagate to subsequent computations and affect downstream results~\citep{oh2011biological,shadbahr2023impact,verma2025robust}. Moreover, downstream performance can be highly sensitive to the choice of imputation method, making it difficult to identify an appropriate imputer for a given task and dataset~\citep{jager2021benchmark,deforth2024performance}. 

\textbf{Estimate the target quantity directly.} In some cases, one can estimate specific targets from incomplete data, including population covariances~\citep{nguyen2022dper,vo2026dperc} and inner products~\citep{yu2025theory}. For matrix multiplication, the target is the realized sum in Equation~\eqref{eq:intro-product}. Each unavailable term is a product of two factors. A singly observed factor can inform the conditional expectation of that product, while a doubly missing term can be estimated by a cross-moment.

We develop \methodfull{} (\method{}) around these four observation patterns. Each output entry uses the corresponding row--column pair, so the two operands can be distinct and have separate observation masks. The approach is particularly natural when the contracted dimension indexes paired observations, as in Gram and cross-view products. The theory specifies the conditions under which coordinate-wise conditioning is sufficient. The same computation can be applied to other products, where the pair-local model serves as a working approximation.

Our contributions are as follows.
\begin{itemize}[leftmargin=*]
    \item We derive a direct operator for the realized product of two incomplete matrices. It uses all available marginal observations and pair-specific overlap, and has the same $O(rds)$ arithmetic order as standard dense multiplication (Section~\ref{sec:method}).
    \item We connect coordinate-wise conditioning to the pair-local minimum mean-squared error (MMSE) oracle, derive gains from conditioning on one-sided observations, and characterize when estimation noise offsets the benefit of using covariance (Section~\ref{sec:theory}).
    \item We evaluate the operator on direct multiplication with various distributions, including departures from the modeling assumptions, as well as application tasks, such as Gram recovery, principal component analysis (PCA), partial least squares (PLS), and item recommendation (Section~\ref{sec:experiments}). The results demonstrate that \method{} performs strongly compared with 15 imputation-based and task-specific baselines.
\end{itemize}

\section{Related Work}
\label{sec:related-work}

We study matrix multiplication under missing completely at random (MCAR), where the observation masks are independent of the underlying matrix values. Missing at random (MAR) mechanisms that depend on observed values and missing not at random (MNAR) mechanisms fall outside the scope of this study. We review two approaches to incomplete operands. One reconstructs them before multiplication, and the other estimates the target quantity directly.

\subsection{Imputation and matrix completion}
This strategy remains an active line of research, as the suitability of a method can depend strongly on the data type, downstream task, and application setting~\citep{le2025imputation,vo2026scziva,ha2026imputation}. Mean imputation predicts missing entries using the observed marginal mean, while KNNI uses observed values from examples with similar available features~\citep{acuna2004treatment,zhang2012nearest}. Iterative tree-based imputation can model nonlinear feature relationships by fitting missing features in succession~\citep{deng2024multiple,nguyen2025imputation}. PICA fits Gaussian moments from available observations and imputes a missing value by conditioning on observed features, with an ensemble over feature subsets to manage sparse overlap~\citep{vo2026pica}. GAIN learns an adversarial imputation model, and MIWAE uses a deep latent variable model fitted to incomplete observations~\citep{yoon2018gain,mattei2019miwae}. These methods yield completed operands that can be reused across downstream tasks. The entry-level objective of reconstruction may differ from the error of the resulting product.

Matrix completion makes the reconstruction target explicit. Classical results recover a partially observed matrix by exploiting global structure, often under low-rank and sampling assumptions~\citep{candes2009exact}. SoftImpute uses singular-value shrinkage to fit a low-rank approximation, while work on robust matrix completion also addresses outlying entries~\citep{mazumder2010spectral,vaknin2026rgnmr}. Completing both operands this way can be effective when their structure is shared across rows or columns. The estimand in this work is the realized product of two incomplete operands, with no rank constraint on either operand. The local design reduces the amount of structure the operator needs to model, at the cost of forgoing information from other rows and columns during product prediction. This trade-off is important for pairs with limited overlap.

\subsection{Direct estimation of the target quantity}

\textbf{Moments and products.} Population covariance estimation under missing data is closely related to the moment-estimation step in \method{}. DPER estimates marginal parameters and uses the overlap between variables to fit pairwise covariances~\citep{nguyen2022dper}. DPERC extends this approach to mixed data~\citep{vo2026dperc}. Another strategy forms pairwise covariance estimates from observed entries and projects the resulting matrix onto the positive-semidefinite cone~\citep{sood2025statistical}. A realized product includes the observed products and the unavailable contributions. In \method{}, the estimated moments predict the latter, while jointly observed products enter the final sum exactly. The example in Section~\ref{sec:oracle} quantifies the benefit of retaining this information even when the population cross-moment is known.

EC-IID uses spectral correction to estimate self-products from incomplete observations~\citep{yu2025theory} and can be adapted to cross-products by extracting the cross block of a joint Gram estimate. Inverse-probability weighting (IPW) scales each jointly observed product by the reciprocal of its observation probability~\citep{seaman2013review}. With known positive probabilities, the weighted sum is unbiased over the masks for each realized product entry.

Gaussian models provide tractable conditional means and are frequently used in missing-data methods~\citep{lee2017multiple,nguyen2022dper}. For the product target, the ingredients are the two conditional means and the unconditional cross-moment. For example, when only $X$ is observed, the conditional expectation of $XY$ is $X\E[Y\mid X]$. When neither factor is observed, it is $\E[XY]=\E[X]\E[Y]+\Cov(X,Y)$ under value-independent masking. The covariance term explains why multiplying two separately predicted values generally fails to recover the conditional product in the doubly missing case. Linearity of the conditional means also occurs outside the Gaussian family, including for elliptical distributions with finite second moments~\citep{landsman2013note}.

\textbf{Spectral recovery and recommendation.} PCA methods designed for incomplete data exploit the structure of the spectral target. HeteroPCA iteratively corrects diagonal terms in a second-order matrix estimate using low-rank spectral information~\citep{yan2024inference}. Probabilistic PCA instead fits a latent variable model, and blockwise PCA can exploit monotone missingness~\citep{tipping1999probabilistic,palummo2024functional,do2024blockwise}. In our PCA experiment, \method{} first estimates the centered self-product and then extracts its leading eigenvalues. The cross-view experiment applies the same product operator before extracting the singular values used by PLS-SVD~\citep{pmlr-v300-mergny26a}.

Item-based collaborative filtering supplies a different use for a product estimate~\citep{sarwar2001item,koren2021advances}. A co-rated cosine computes each similarity from users who rated both items, and overlap shrinkage dampens similarities based on few co-ratings. Our application estimates the item--item Gram matrix of rating residuals using the four observation patterns, then normalizes it to obtain similarities. The comparison keeps the downstream ranking rule fixed so that each method is assessed on the item relationships it supplies.

\section{The Proposed Method: \method{} Operator}
\label{sec:method}
This section introduces the \method{} operator, beginning by formulating the problem in~\Cref{sec:problem}. Next, in~\Cref{sec:gaussian-estimator}, we derive the Gaussian conditional-product estimator and its parameter estimates.~\Cref{sec:m3-operator} then presents the resulting \method{} operator, implementation details, and computational complexity. All proofs are deferred to Appendix~\ref{app:proofs}.
\subsection{Problem Formulation}
\label{sec:problem}

Let $\mathbf A\in\R^{r\times d}$ and $\mathbf B\in\R^{d\times s}$ be incomplete matrices with observation masks $\mathbf M^A$ and $\mathbf M^B$, respectively, where mask value $1$ indicates an observed entry. We use $A_{ik}$ and $B_{kj}$ to denote the underlying values, whether observed or missing. For a fixed $(i,j)$, let $X_k$ and $Y_k$ denote the $k$th entries of row $i$ of $\mathbf A$ and column $j$ of $\mathbf B$, respectively:
\begin{equation}
X_k=A_{ik}, \qquad Y_k=B_{kj}, \qquad k=1,\ldots,d.
\end{equation}

The observed information of the $k$th product term is
$O_k=(M^A_{ik},M^B_{kj},M^A_{ik}X_k,M^B_{kj}Y_k)$.
The coordinates can be partitioned into four observation patterns:
\begin{align}
\mathcal I^{11}_{ij}
&=\{k:M^A_{ik}=1,\ M^B_{kj}=1\},
&
\mathcal I^{10}_{ij}
&=\{k:M^A_{ik}=1,\ M^B_{kj}=0\},
\nonumber\\
\mathcal I^{01}_{ij}
&=\{k:M^A_{ik}=0,\ M^B_{kj}=1\},
&
\mathcal I^{00}_{ij}
&=\{k:M^A_{ik}=0,\ M^B_{kj}=0\}.
\label{eq:missingness-patterns}
\end{align}

A complete-pair estimator discards the one-sided observations in
$\mathcal I^{10}_{ij}$ and $\mathcal I^{01}_{ij}$.
For an integrable product $X_kY_k$, the natural coordinate-wise predictor is $\E[X_kY_k\mid O_k]$. Summing these predictors gives $\widetilde C_{ij}=\sum_{k=1}^{d}\E[X_kY_k\mid O_k]$. Section~\ref{sec:oracle} gives conditions under which this sum is the MMSE predictor of the realized entry $C_{ij}$. We first derive a closed-form working model for the individual contributions.

\subsection{Gaussian Conditional-Product Estimator}
\label{sec:gaussian-estimator}

\begin{assumption}
\label{assum:Gauss}
For each output pair $(i,j)$,
\begin{equation}
\begin{pmatrix}
X_k\\
Y_k
\end{pmatrix}
\overset{\mathrm{i.i.d.}}{\sim}
\mathcal N_2
\left(
\begin{pmatrix}
\mu_i^A\\
\mu_j^B
\end{pmatrix},
\begin{pmatrix}
v_i^A & \tau_{ij}\\
\tau_{ij} & v_j^B
\end{pmatrix}
\right), \qquad k=1,\ldots,d,
\label{eq:pair-gaussian}
\end{equation}
where $v_i^A>0$, $v_j^B>0$, and $\tau_{ij}^2<v_i^Av_j^B$. Moreover, the observation masks are supposed to be independent of the underlying values $(X_k,Y_k)$.
\end{assumption}

Assumption~\ref{assum:Gauss} specifies a bivariate model separately for each output entry. The model is most natural when the contracted index $k$ runs over comparable paired observations. It can accommodate shared structure across rows or columns, for example through a Gaussian latent factor. In applications with heterogeneous coordinates, the fitted moments describe a working approximation across the contracted index.

\begin{proposition}
\label{prop:conditional-product}
Under Assumption~\ref{assum:Gauss},
\begin{equation}
\E[X_kY_k\mid O_k] =
\begin{cases}
X_kY_k, & k\in\mathcal I^{11}_{ij},
\\[1mm]
X_k\left[\mu_j^B+\dfrac{\tau_{ij}}{v_i^A}(X_k-\mu_i^A)\right], & k\in\mathcal I^{10}_{ij},
\\[3mm]
Y_k\left[\mu_i^A+\dfrac{\tau_{ij}}{v_j^B}(Y_k-\mu_j^B)\right],& k\in\mathcal I^{01}_{ij},
\\[3mm]
\mu_i^A\mu_j^B+\tau_{ij}, & k\in\mathcal I^{00}_{ij}.
\end{cases}
\label{eq:gaussian-contribution}
\end{equation}
\end{proposition}

With value-independent masks, the same four expressions apply whenever the two conditional means are linear with the indicated covariance-to-variance slopes. This includes bivariate Student-$t$ distributions with finite second moments~\citep{landsman2013note}. The Gaussian working likelihood below still defines how the moments are fitted, and the error magnitudes in Theorem~\ref{thm:gain} use Gaussian fourth moments.

The five moments $\theta_{ij}=(\mu_i^A,\mu_j^B,v_i^A,v_j^B,\tau_{ij})$ determine the conditional product.
These quantities are unknown in practice and must therefore be estimated from the observed entries. Importantly, the marginal moments can exploit all individually observed coordinates, whereas the dependence term $\tau_{ij}$ requires jointly observed pairs. To estimate these quantities, define the observed-coordinate sets $\mathcal O_i^A=\{k:M^A_{ik}=1\}$ and $\mathcal O_j^B=\{k:M^B_{kj}=1\}$, and let $m_{ij}=|\mathcal I^{11}_{ij}|$. The following proposition characterizes the resulting plug-in estimators and reduces estimation of the pair-specific dependence parameter to a polynomial equation.

\begin{proposition}
\label{thm:moment-estimation}
Under Assumption~\ref{assum:Gauss}, the observed entries of each marginal yield the Gaussian maximum-likelihood estimates below when the relevant count is positive. A positive empirical variance is required for an interior maximum in the Gaussian variance parameter.
\begin{equation}
\begin{aligned}
\widehat\mu_i^A
&=
\frac{1}{|\mathcal O_i^A|}
\sum_{k\in\mathcal O_i^A}A_{ik},
&
\widehat v_i^A
&=
\frac{1}{|\mathcal O_i^A|}
\sum_{k\in\mathcal O_i^A}
(A_{ik}-\widehat\mu_i^A)^2,
\\
\widehat\mu_j^B
&=
\frac{1}{|\mathcal O_j^B|}
\sum_{k\in\mathcal O_j^B}B_{kj},
&
\widehat v_j^B
&=
\frac{1}{|\mathcal O_j^B|}
\sum_{k\in\mathcal O_j^B}
(B_{kj}-\widehat\mu_j^B)^2.
\end{aligned}
\label{eq:marginal-moment-estimators}
\end{equation}

Using the jointly observed coordinates, define
\begin{equation}
S_{ij}^A = \sum_{k\in\mathcal I^{11}_{ij}}(A_{ik}-\widehat\mu_i^A)^2,
S_{ij}^B=\sum_{k\in\mathcal I^{11}_{ij}}(B_{kj}-\widehat\mu_j^B)^2,
S_{ij}^{AB}=\sum_{k\in\mathcal I^{11}_{ij}}(A_{ik}-\widehat\mu_i^A)(B_{kj}-\widehat\mu_j^B).
\label{eq:complete-pair-statistics}
\end{equation}

For
$|t|\le(1-\epsilon)\sqrt{\widehat v_i^A\widehat v_j^B}$,
any interior maximizer of the plug-in log-likelihood for $\tau_{ij}$ must be a real root of
\begin{equation}
p_{ij}(t) = m_{ij}t^3 - S_{ij}^{AB}t^2+\left(\widehat v_j^BS_{ij}^A+\widehat v_i^AS_{ij}^B-m_{ij}\widehat v_i^A\widehat v_j^B\right)t-\widehat v_i^A\widehat v_j^BS_{ij}^{AB}.
\label{eq:covariance-cubic}
\end{equation}
\end{proposition}

\subsection{\method{} Operator, Implementation, and Complexity}
\label{sec:m3-operator}

\paragraph{Operator.} The practical \method operator is obtained by substituting the estimated moments into the conditional-product rule of Proposition~\ref{prop:conditional-product}. For each output entry,
\begin{equation}
\begin{aligned}
\widehat C_{ij} = & \sum_{k\in\mathcal I^{11}_{ij}}A_{ik}B_{kj}+\sum_{k\in\mathcal I^{10}_{ij}}A_{ik}\left[\widehat\mu_j^B+\frac{\widehat\tau_{ij}}{\widehat v_i^A}(A_{ik}-\widehat\mu_i^A)\right]
\\
&+\sum_{k\in\mathcal I^{01}_{ij}}B_{kj}\left[\widehat\mu_i^A+\frac{\widehat\tau_{ij}}{\widehat v_j^B}(B_{kj}-\widehat\mu_j^B)\right]+|\mathcal I^{00}_{ij}|\left(\widehat\mu_i^A\widehat\mu_j^B+\widehat\tau_{ij}\right).
\end{aligned}
\label{eq:m3-product}
\end{equation}
The resulting matrix estimate is $\widehat{\mathbf C}=[\widehat C_{ij}]_{i=1,j=1}^{r,s}$. 

\paragraph{Implementation notes.}
For fixed marginal estimates, the plug-in log-likelihood used to select the covariance is:
\begin{equation}
\ell_{ij}(t) =-\frac{m_{ij}}{2}\log\left(\widehat v_i^A\widehat v_j^B-t^2\right)-\frac{\widehat v_j^BS_{ij}^A+\widehat v_i^AS_{ij}^B-2tS_{ij}^{AB}}{2\left(\widehat v_i^A\widehat v_j^B-t^2\right)}.
\label{eq:profile-likelihood}
\end{equation}
Differentiating $\ell_{ij}(t)$ gives the cubic in Equation~\eqref{eq:covariance-cubic}. We evaluate the likelihood at every feasible real root and at the two ends of the admissible interval. The candidate with the largest value is $\widehat\tau_{ij}^{\mathrm{PL}}$. This comparison includes boundary solutions and applies even when the cubic has just one feasible root. When $m_{ij}=0$, we set $\widehat\tau_{ij}^{\mathrm{PL}}=0$ because the pair has no overlap.

To reduce instability when the overlap is small, the covariance estimate is shrunk according to
\begin{equation}
\widetilde\tau_{ij}=\frac{m_{ij}}{m_{ij}+\lambda_\tau}\widehat\tau_{ij}^{\mathrm{PL}},
\label{eq:tau-shrink}
\end{equation}
and clipped to a numerical stability interval:
\begin{equation}
\widehat\tau_{ij}=\clip\left(\widetilde\tau_{ij},-(1-\epsilon)\sqrt{\widehat v_i^A\widehat v_j^B},(1-\epsilon)\sqrt{\widehat v_i^A\widehat v_j^B}\right).
\label{eq:tau-clip}
\end{equation}
The Cauchy--Schwarz bound on the covariance magnitude is $\sqrt{\widehat v_i^A\widehat v_j^B}$ for the fitted marginals. With positive variances, the factor $1-\epsilon$ keeps the determinant of the fitted covariance matrix strictly positive. Equation~\eqref{eq:tau-shrink} is a post-estimation stabilization step: its multiplier tends to zero at small overlap relative to $\lambda_\tau$ and approaches one as overlap grows. The likelihood is maximized before shrinkage, and the algorithm solves no penalized-likelihood objective. Algorithm~\ref{alg:m3} summarizes the computation. Appendix~\ref{app:m3-implementation} describes the safeguards for degenerate observed marginals.

\begin{algorithm}[t]
\caption{\method: Missing-aware matrix multiplication}
\label{alg:m3}
\begin{algorithmic}[1]
\Require Incomplete matrices $\mathbf A,\mathbf B$; masks $\mathbf M^A,\mathbf M^B$; shrinkage $\lambda_\tau$; stability constant $\epsilon$.
\Ensure Product estimate $\widehat{\mathbf C}$.

\State Estimate row moments
$\{\widehat\mu_i^A,\widehat v_i^A\}_{i=1}^{r}$
and column moments
$\{\widehat\mu_j^B,\widehat v_j^B\}_{j=1}^{s}$.

\For{$i=1,\ldots,r$}
    \For{$j=1,\ldots,s$}
        \State Determine the four observation patterns in Equation~\eqref{eq:missingness-patterns}.
        \State Compute $S_{ij}^A$, $S_{ij}^B$, $S_{ij}^{AB}$, and $m_{ij}$.
        \State Estimate $\widehat\tau_{ij}^{\mathrm{PL}}$ from Equation~\eqref{eq:covariance-cubic} and $\ell_{ij}$.
        \State Shrink and clip $\widehat\tau_{ij}$ using Equations~\eqref{eq:tau-shrink}--\eqref{eq:tau-clip}.
        \State Compute $\widehat C_{ij}$ using Equation~\eqref{eq:m3-product}.
    \EndFor
\EndFor

\State \Return $\widehat{\mathbf C}$.
\end{algorithmic}
\end{algorithm}

\paragraph{Computational complexity.}
Estimating all marginal moments costs $O((r+s)d)$. For each output pair, accumulating the sufficient statistics and evaluating Equation~\eqref{eq:m3-product} costs $O(d)$, while solving the cubic and comparing its finite candidate set costs $O(1)$. The total arithmetic cost is $O(rds)$. A pair-by-pair implementation uses $O(rs+r+s)$ storage beyond the inputs and their masks, including the output. Vectorized implementations can use additional working arrays. Both \method{} and impute-then-compute pipelines incur the cost of forming an $r\times s$ product. Their wall-clock times also reflect distinct constant factors and, for the latter, operand reconstruction. Independently of these computational costs, a short contracted dimension $d$ limits the data available for each pair-specific covariance estimate.

\paragraph{Zero-dependence baseline.}
Setting $\widehat\tau_{ij}=0$ for all pairs reduces Equation~\eqref{eq:m3-product} to the product of the two operands completed with the same estimated marginal means. This is the direct-product mean-imputation baseline.

\section{Theoretical Guarantees}
\label{sec:theory}
We first characterize the oracle for the realized product, then compare it with two simpler rules under the Gaussian model. We conclude with a finite-sample comparison that isolates the effect of estimating the covariance. Appendix~\ref{app:proofs} contains the proofs.

\subsection{Oracle optimality for the realized product}
\label{sec:oracle}
\begin{assumption}[]
\label{ass:pair-local}
For a fixed output pair $(i,j)$, the tuples $(X_k,Y_k,M^A_{ik},M^B_{kj})$ are independent across $k=1,\ldots,d$, with $\E[X_k^2Y_k^2]<\infty$. Let $\mathcal F_{ij}=\sigma(O_1,\ldots,O_d)$ denote the pair-local observed information.
\end{assumption}

\begin{theorem}[]
\label{thm:oracle}
Under Assumption~\ref{ass:pair-local},
\begin{equation}
\widetilde C_{ij} = \sum_{k=1}^{d}\E[X_kY_k\mid O_k] =
\E[C_{ij}\mid\mathcal F_{ij}].
\label{eq:oracle-conditional}
\end{equation}
Moreover, for every square-integrable $\mathcal F_{ij}$-measurable estimator $T$,
\begin{equation}
\E[(C_{ij}-\widetilde C_{ij})^2] \le \E[(C_{ij}-T)^2].
\label{eq:oracle-risk}
\end{equation}
Consequently, $\widetilde C_{ij}$ uniquely minimizes the mean-squared product error, up to almost-sure equality, among all estimators based on the same pair-local information.
\end{theorem}

The result applies the classical MMSE property of conditional expectation to the observed row--column pair. Independence across coordinates makes $O_k$ sufficient for predicting its own product contribution even when the predictor has access to the full pair. This step uses neither Gaussianity nor identical distributions. If coordinates are dependent, observations at other coordinates can inform the missing term, and the equality in Equation~\eqref{eq:oracle-conditional} can fail. Other rows or columns may also carry information outside $\mathcal F_{ij}$.

\paragraph{Realized products and population moments.}
Consider independent standard Gaussian factors, independent coordinates, and independent observation indicators with probability $1/2$ for each factor. The predictor based only on the known population cross-moment is zero, with risk $\E[C_{ij}^2]=d$. The pair-local oracle retains every jointly observed product. Each term is jointly observed with probability $1/4$, giving oracle risk $3d/4$. The relative difference is $25\%$ at every $d$. This example isolates the information in realized observed products and complements the dependence gains below.

\subsection{Gains from dependence and observed values}
\label{sec:oracle-gains}

\begin{theorem}[]
\label{thm:gain}
Under Assumption~\ref{assum:Gauss}, let $\psi^\star$ denote the conditional-product rule in Equation~\eqref{eq:gaussian-contribution}, and let $\psi_0$ denote the same rule with $\tau_{ij}=0$. For each observation pattern $(a,b)\in\{0,1\}^2$, define the mean-squared error of a rule $\psi$ as $\MSE_{ab}(\psi)=\E\!\left[(X_kY_k-\psi(O_k))^2\mid k\in\mathcal I^{ab}_{ij}\right]$. Then
\begin{equation}
\MSE_{ab}(\psi_0) - \MSE_{ab}(\psi^\star) = 
\begin{cases}
0, & (a,b)=(1,1),\\[1mm]
\tau_{ij}^2\left(3+\dfrac{(\mu_i^A)^2}{v_i^A}\right), & (a,b)=(1,0),\\[3mm]
\tau_{ij}^2\left(3+\dfrac{(\mu_j^B)^2}{v_j^B}\right), & (a,b)=(0,1),\\[3mm]
\tau_{ij}^2, & (a,b)=(0,0).
\end{cases}
\label{eq:exact-gain}
\end{equation}
When $\tau_{ij}\ne0$, exploiting dependence strictly reduces the oracle MSE for each incomplete pattern with positive probability.
\end{theorem}
For centered Gaussian factors, the gains relative to the zero-dependence rule are $3\tau_{ij}^2$ for each one-sided pattern and $\tau_{ij}^2$ when both factors are missing. These values concern oracle rules with known moments.

\paragraph{Conditioning versus a constant covariance correction.}
The same marginal moments and covariance can be used in a simpler rule that adds a constant $\tau_{ij}$ to the zero-dependence contribution for every incomplete pattern. The rule preserves the unconditional cross-moment for each such pattern under value-independent missingness. For the pattern in which only $X_k$ is observed, the oracle uses the data-dependent multiplier $X_k(X_k-\mu_i^A)/v_i^A$ on $\tau_{ij}$. The gain over the constant correction is
\begin{equation}
\MSE_{10}(\psi_{\mathrm{const}})-\MSE_{10}(\psi^\star)
=\tau_{ij}^2\left(2+\frac{(\mu_i^A)^2}{v_i^A}\right).
\label{eq:constant-gain}
\end{equation}
The expression for the other one-sided pattern interchanges the two marginals. The rules coincide for jointly observed and doubly missing products. The constant-correction ablation in Section~\ref{sec:results-ablation} tests this distinction with estimated moments.

\subsection{Finite-sample covariance estimation}
\label{sec:covariance-risk}
With the true marginal moments held fixed, write $\widetilde C_{ij}(t)$ for the product prediction when the covariance is set to $t$. Equation~\eqref{eq:gaussian-contribution} is affine in $t$, so
\begin{equation}
\begin{aligned}
\widetilde C_{ij}(t)&=\widetilde C_{ij}(0)+t H_{ij},\\
H_{ij}
&=\sum_{k\in\mathcal I_{ij}^{10}}\frac{X_k(X_k-\mu_i^A)}{v_i^A}
 +\sum_{k\in\mathcal I_{ij}^{01}}\frac{Y_k(Y_k-\mu_j^B)}{v_j^B}
 +|\mathcal I_{ij}^{00}|.
\end{aligned}
\label{eq:covariance-sensitivity}
\end{equation}
Under Assumptions~\ref{assum:Gauss} and~\ref{ass:pair-local}, $\widetilde C_{ij}(\tau_{ij})$ is the oracle. For any pair-local covariance estimate $\widehat\tau_{ij}$ yielding a square-integrable prediction, orthogonality of the oracle residual gives
\begin{equation}
\begin{aligned}
&\E\!\left[(C_{ij}-\widetilde C_{ij}(\widehat\tau_{ij}))^2\right]
 -\E\!\left[(C_{ij}-\widetilde C_{ij}(0))^2\right]\\
&\hspace{2em}=\E\!\left[H_{ij}^2(\widehat\tau_{ij}-\tau_{ij})^2\right]
 -\tau_{ij}^2\,\E[H_{ij}^2].
\end{aligned}
\label{eq:covariance-risk}
\end{equation}
The covariance correction improves on the known-marginal zero-dependence rule precisely when the first term on the right is smaller than the second. The weighting by $H_{ij}^2$ accounts for the sensitivity of the realized product to covariance error. At $\tau_{ij}=0$ there is no oracle gain from covariance. Weak dependence leaves little room for estimation error, especially when only a few pairs are jointly observed. This comparison holds the marginal moments fixed. Estimating them introduces additional error, and shrinkage offers no unconditional finite-sample improvement guarantee. Appendix~\ref{app:failure-modes} examines this trade-off empirically.

Under the Gaussian model, as the number of observations in each marginal and the overlap grow, consistency of the moment estimates implies convergence of the plug-in rule to the oracle for a fixed contribution, provided the true covariance lies inside the stability interval and the usual likelihood regularity conditions hold~\citep{van2000asymptotic}. This statement concerns the contribution-level approximation. The finite-sample risk of the summed, fully fitted product can differ from its oracle risk.

\section{Experiments and Results}
\label{sec:experiments}

\subsection{Experimental setup}
\label{sec:exp-setup}
\paragraph{Datasets.}
We synthesize data for direct matrix multiplication, allowing controlled evaluation across different distributions. Self-product experiments use ANES96, Fair, RandHIE, Economics, and Texas Housing, while cross-view experiments use Diamonds, Breast Cancer, Gapminder, and Seals~\citep{seabold2010statsmodels,wickham2016ggplot2,pedregosa2011scikit,bryan2025gapminder}. For the recommendation experiment, we use the Jester explicit-rating dataset~\citep{goldberg2001eigentaste}.

\paragraph{Missingness.}
For the direct-multiplication, self-product, and cross-view benchmarks, missing values are generated under the MCAR mechanism at rates of $20\%$, $30\%$, $50\%$, and $70\%$, following the masking procedure of~\cite{vo2026pica}. In the recommendation experiment, $40\%$ of each user's ratings are first held out for evaluation, after which $50\%$ of the remaining training ratings are independently masked under MCAR. 

\paragraph{Compared methods.} We compare \method{} with two groups of competitors. For each method, including M$^3$, we use a fixed hyperparameter configuration across all applicable experiments; implementation details are provided in Appendices~\ref{app:m3-implementation} and~\ref{app:baselines}.
\begin{itemize}
    \item \textbf{Imputation methods.} We include seven representative methods spanning a broad range of techniques, from simple statistical and neighborhood-based approaches to low-rank, tree-based, and deep generative methods: Mean, KNNI~\citep{zhang2012nearest}, SoftImpute~\citep{mazumder2010spectral}, GAIN~\citep{yoon2018gain}, PICA~\citep{vo2026pica}, XGBI~\citep{deng2024multiple}, and MIWAE~\citep{mattei2019miwae}. 
    \item \textbf{Task-specific methods.} We additionally include task-specific competitors when applicable: Pairwise-PSD~\citep{sood2025statistical}, HeteroPCA~\citep{yan2024inference}, and EC-IID~\citep{yu2025theory} are used for self-products; IPW~\citep{seaman2013review} is included in cross-view products. Gram recovery additionally includes DPER~\citep{nguyen2022dper}, while PCA includes PPCA-EM~\citep{palummo2024functional}. For recommendation, we include CoRated-ItemKNN~\citep{sarwar2001item} and Shrunk-ItemKNN~\citep{koren2021advances} as task-specific item-based collaborative-filtering baselines. 
\end{itemize}

\paragraph{Metrics.} Unless otherwise stated, recovery quality is measured by the relative error
\begin{equation}
E_{\mathrm{rel}}(\widehat{\mathbf T},\mathbf T)=\frac{\|\widehat{\mathbf T}-\mathbf T\|}{\|\mathbf T\|},
\label{eq:relative-error}
\end{equation}
where $\mathbf T$ denotes the target quantity computed from the complete data. Lower values indicate better recovery. We use the Frobenius norm for matrices and the $\ell_2$ norm for vectors. All results are averaged over 10 independent runs. For each experimental setting and random seed, identical observation masks are used across competing methods. Complete numerical results are reported in Appendix~\ref{app:results}.
\begin{figure}[t]
    \centering
    \includegraphics[width=\linewidth]{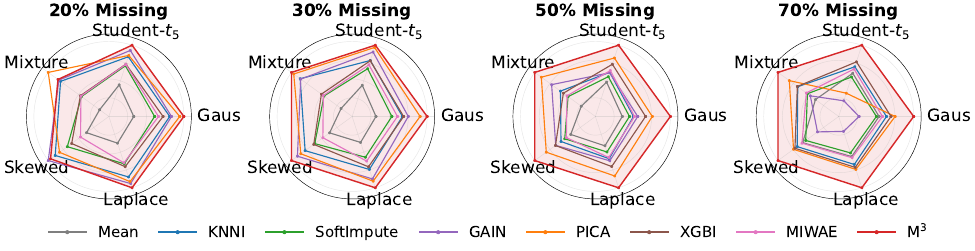}
    \caption{Direct product recovery under MCAR. Each axis shows the lowest mean error for its distribution divided by the method's mean error. Larger values are better. Table~\ref{tab:direct-multiplication} gives the details.}
    \label{fig:direct}
\end{figure}
\begin{figure}[t]
    \centering
    \begin{minipage}[t]{0.49\linewidth}
        \centering
        \includegraphics[width=\linewidth]{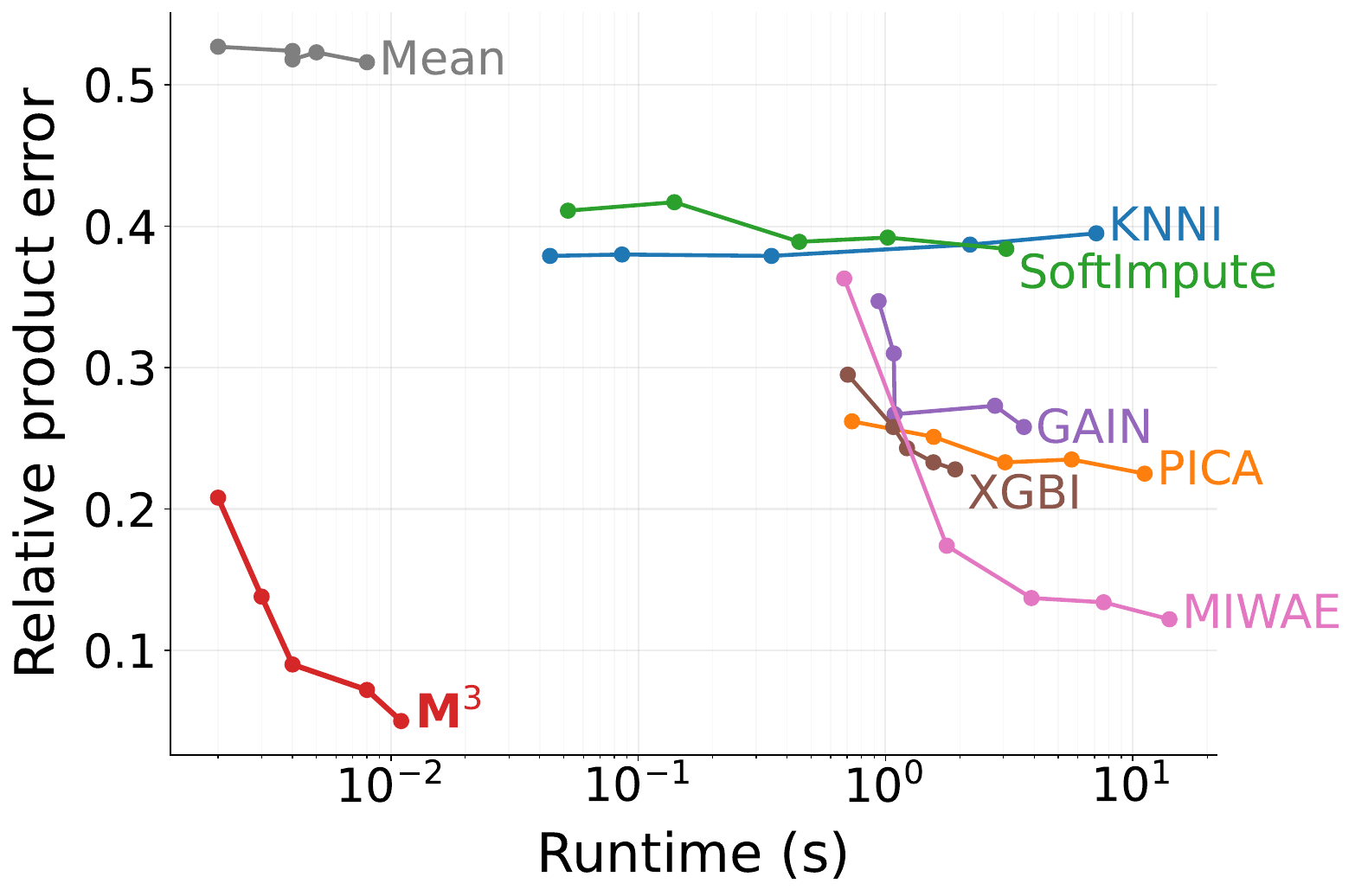}
    \end{minipage}
    \hfill
    \begin{minipage}[t]{0.49\linewidth}
        \centering
        \includegraphics[width=\linewidth]{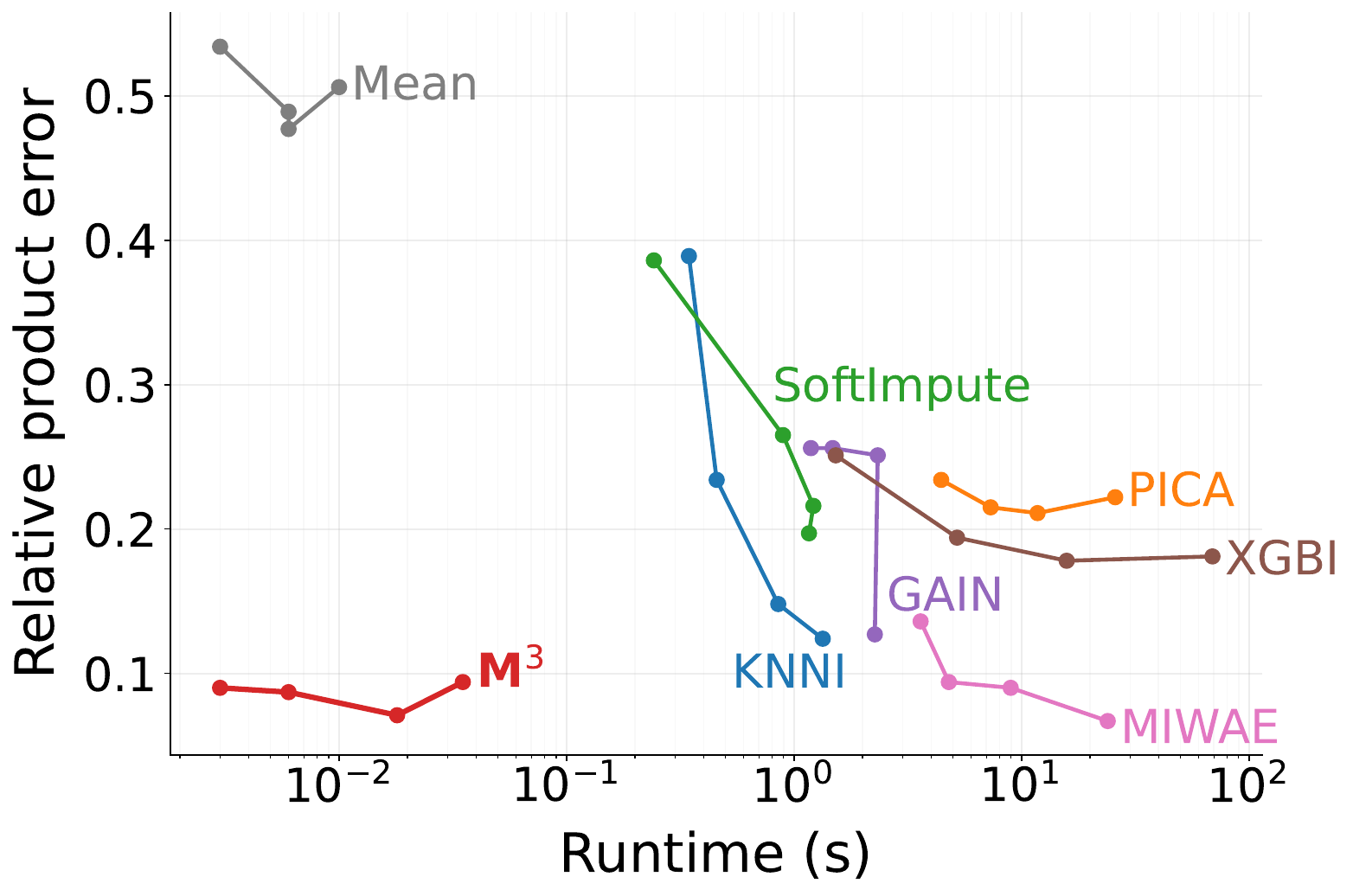}
    \end{minipage}
    \caption{Controlled scaling experiments under $50\%$ MCAR missingness and Gaussian data. \textbf{(Left)} inner-dimension scaling with $r=s=16$ and increasing $d\in\{256,512,1024,2048,4096\}$. \textbf{(Right)} outer-dimension scaling with $d=1024$ and increasing $r=s\in\{16,32,64,128\}$. Tables~\ref{tab:simulation2} and~\ref{tab:simulation3} report the detailed numerical results.}
    \label{fig:scaling}
\end{figure}
\subsection{Direct recovery and computational scaling}
\label{sec:exp-direct}

We first isolate product recovery from any downstream transformation. We generate $\mathbf A\in\R^{16\times256}$ and $\mathbf B\in\R^{256\times16}$ with corresponding coordinates drawn from a shared latent-factor construction. The Gaussian case follows the pair-local working model conditional on its means and loadings. We also evaluate Student-$t_5$, shifted Gaussian-mixture, skewed, and Laplace variants to examine how the fitted rule behaves under distributional departures. After masking the operands independently, we compare the estimated product with the original $\mathbf A\mathbf B$ using relative Frobenius error. The generators are specified in Appendix~\ref{app:synthetic}.

\method{} achieves the lowest mean product error in 18 of the 20 distribution--missing-rate settings (Figure~\ref{fig:direct} and Table~\ref{tab:direct-multiplication}). At $20\%$ missingness, PICA leads for the Gaussian mixture ($0.047$ versus $0.056$) and GAIN leads for skewed data ($0.100$ versus $0.104$). At $30\%$, $50\%$, and $70\%$ missingness, \method{} has the lowest mean error for all five distributions. At $70\%$ missingness its improvement over the next-best method ranges from about $19\%$ to $26\%$ across the five settings. The results for the four non-Gaussian generators indicate that the fitted working model can remain effective under the departures tested here.

\paragraph{Contracted versus outer dimensions.}
We vary the matrix dimensions separately under Gaussian data and $50\%$ MCAR (Figure~\ref{fig:scaling}; Tables~\ref{tab:simulation2} and~\ref{tab:simulation3}). With $r=s=16$, increasing $d$ from $256$ to $4096$ gives more observations per output pair. The mean error of \method{} falls from $0.208$ to $0.050$, with runtime increasing from $0.002$ to $0.011$ seconds. At fixed $d=1024$, increasing $r=s$ adds output pairs. \method{} has the lowest error at $r=s=16,32,64$. At $r=s=128$, MIWAE is more accurate ($0.067$ versus $0.094$), while \method{} takes $0.035$ seconds versus $23.920$ for MIWAE. We also evaluate joint scaling of all three dimensions under Gaussian and Student-$t_5$ data (Tables~\ref{tab:simulation1} and~\ref{tab:simulation4}, respectively). With a short contracted dimension $(r,d,s)=(256,64,256)$, \method{} has the lowest mean error at $20\%$ and $50\%$ missingness, and MIWAE leads at $30\%$ and $70\%$. The mean runtime of \method{} ranges from $0.034$ to $0.050$ seconds, while mean imputation is faster, and the other imputations in the comparison take longer (Table~\ref{tab:short-inner}). 

\subsection{Self-products for Gram recovery and PCA}
\label{sec:exp-self}

We estimate the centered Gram matrix $\mathbf X_c^\top\mathbf X_c$ on ANES96, Fair, RandHIE, Economics, and Texas Housing~\citep{seabold2010statsmodels,wickham2016ggplot2}. Gram error measures recovery of all pairwise second-order relationships. PCA error measures recovery of the two leading eigenvalues, which quantify variation along the leading components (Appendix~\ref{app:self-details}).

\begin{figure}[t]
    \centering
    \includegraphics[width=\linewidth]{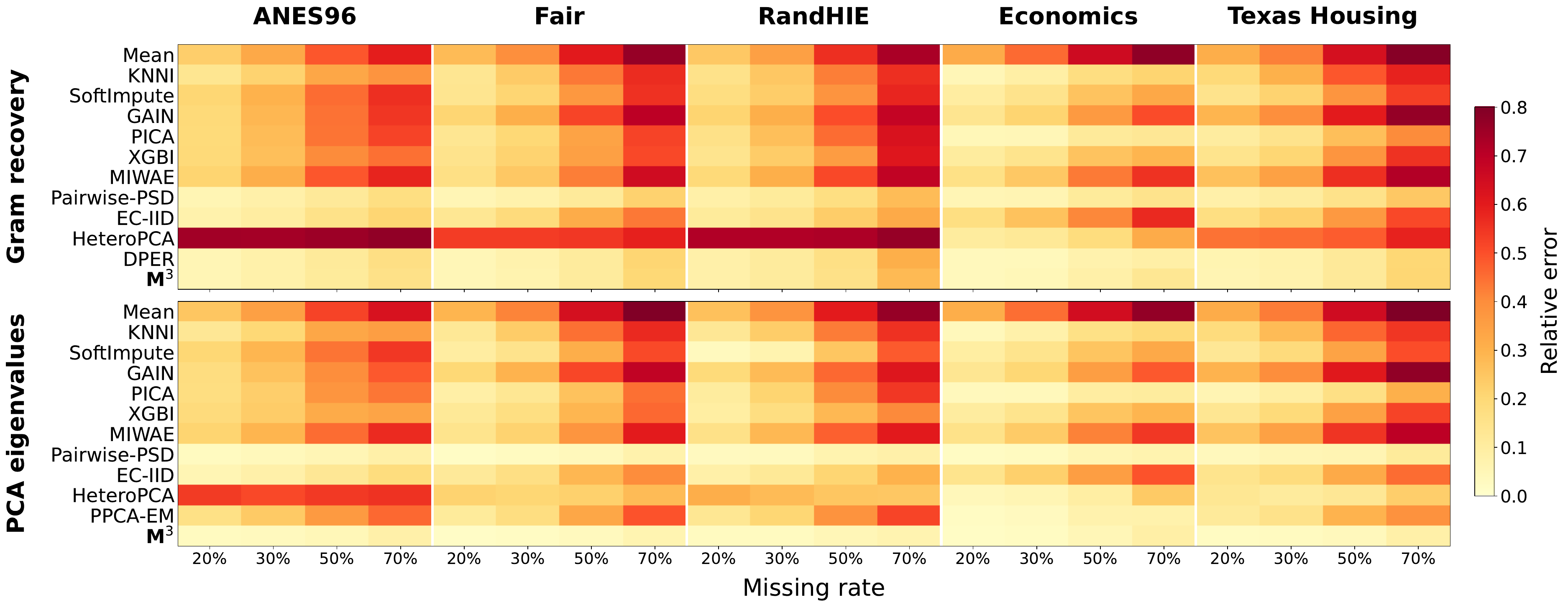}
    \caption{Relative error of the centered Gram matrix (top) and its two leading PCA eigenvalues (bottom). Tables~\ref{tab:gram-recovery} and~\ref{tab:pca-eigen} give the numerical results.}
    \label{fig:self-product}
\end{figure}

Figure~\ref{fig:self-product} compares error for the two targets. For Gram recovery, \method{} has the lowest or tied-lowest mean error in 15 of the 20 settings (Table~\ref{tab:gram-recovery}). At $70\%$ missingness on ANES96 and Fair, its errors are $0.157$ and $0.199$, respectively, compared with $0.381$ and $0.512$ for the strongest imputation baselines. A specialized estimator can still be preferable: at $70\%$ missingness DPER leads on Economics ($0.087$ versus $0.129$), and EC-IID has lower mean error on RandHIE ($0.274$ versus $0.280$).

\method{} has the lowest mean eigenvalue error in 19 of the 20 settings, and the mean error stays below $0.1$ in every setting (Table~\ref{tab:pca-eigen}). At $70\%$ missingness on Economics, Pairwise-PSD has the lowest error ($0.068$ versus $0.086$). On RandHIE at that same rate, \method{} has the lowest PCA error despite trailing EC-IID on the full Gram matrix. This illustrates why the two metrics answer different questions.

\subsection{Cross-view products for PLS spectral recovery}
\label{sec:exp-pls}

We split features from the same observations into two views $\mathbf X\in\R^{n\times p}$ and $\mathbf Y\in\R^{n\times q}$. The target is the cross-product $\mathbf S_{XY}=n^{-1}\mathbf X_c^\top\mathbf Y_c$ for the centered, standardized views. We evaluate the two leading singular values of this matrix, which measure the strength of the leading cross-view associations extracted by PLS-SVD~\citep{pmlr-v300-mergny26a}. Diamonds, Breast Cancer, Gapminder, and Seals provide four feature partitions~\citep{wickham2016ggplot2,pedregosa2011scikit,bryan2025gapminder}. We mask the two views independently. Appendix~\ref{app:pls-details} specifies the feature partitions and the spectral metric. The imputation baselines reconstruct $[\mathbf X,\mathbf Y]$ before computing the cross-product. \method{} estimates the product directly from the incomplete views. IPW weights each complete-pair term by the inverse of its joint observation probability. The estimate is unbiased entrywise over the masks under independent MCAR.

\begin{figure}[t]
    \centering
    \includegraphics[width=\linewidth]{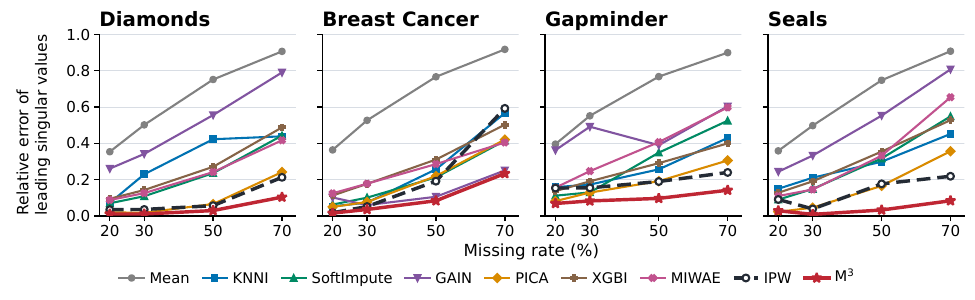}
    \caption{Relative error of the top two cross-view singular values. The dashed IPW curve uses only jointly observed terms. Table~\ref{tab:pls-singular} gives the numerical results.}
    \label{fig:pls}
\end{figure}

\method{} has the lowest mean singular-value error in 15 of 16 settings (Figure~\ref{fig:pls}). PICA leads on Seals at $20\%$ missingness ($0.023$ versus $0.029$). \method{} has lower mean error than IPW in every setting. At $70\%$ missingness, IPW is the strongest competing method on Diamonds, Gapminder, and Seals, with errors of $0.213$, $0.240$, and $0.219$ compared with $0.104$, $0.142$, and $0.084$ for \method{}, respectively. On Breast Cancer, GAIN is the closest baseline at that rate ($0.251$ versus $0.234$).

\subsection{Item-based recommendation}
\label{sec:exp-rs}
\begin{figure}[t]
    \centering
    \includegraphics[width=\linewidth]{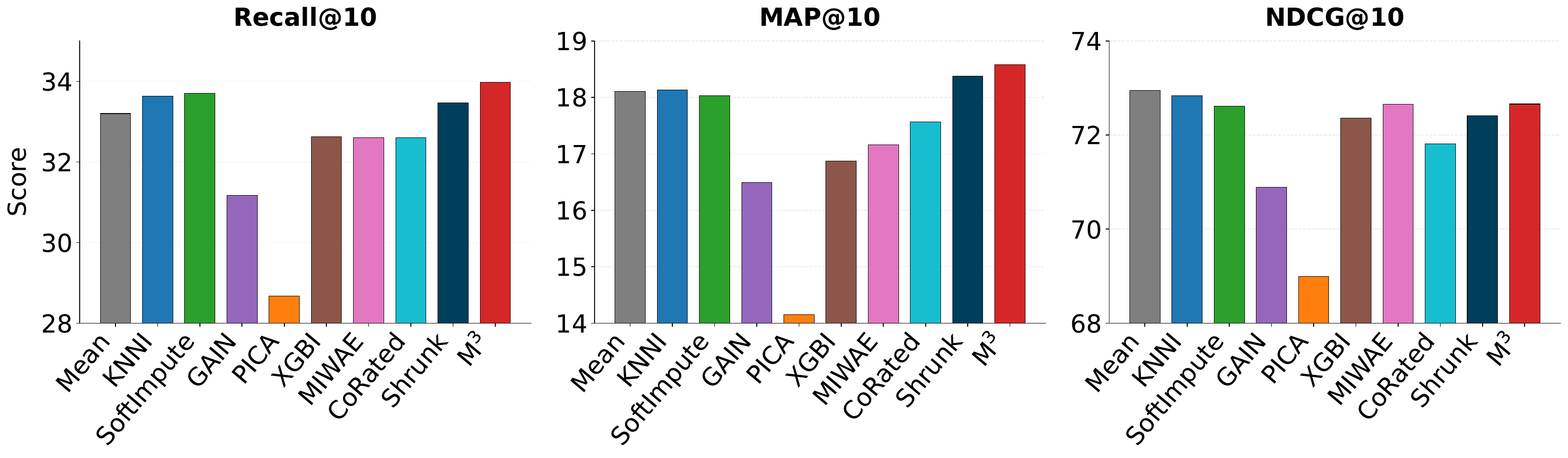}
    \caption{Ranking on Jester using a common ItemKNN rule. Scores are percentages. Table~\ref{tab:rs_10} gives the numerical results.}
    \label{fig:rs_10}
\end{figure}
We evaluate item recommendation on a $1000\times100$ subset of Jester~\citep{goldberg2001eigentaste}, following the holdout and masking protocol in Section~\ref{sec:exp-setup}. After removing global, user, and item biases, \method{} estimates the item--item Gram matrix $\mathbf Z^\top\mathbf Z$ from incomplete rating residuals, while imputation methods use completed residuals. Both convert the resulting Gram matrices to cosine similarities. CoRated-ItemKNN uses jointly observed ratings, and Shrunk-ItemKNN additionally applies overlap shrinkage $n_{ij}/(n_{ij}+50)$, where $n_{ij}$ denotes the number of co-ratings~\citep{sarwar2001item,koren2021advances}.

All methods share the same bias-corrected ItemKNN ranking rule with ten neighbors selected by absolute similarity. Performance is evaluated using Recall@10, mean average precision (MAP@10), and normalized discounted cumulative gain (NDCG@10), with details provided in Appendix~\ref{app:rs-details}. \method{} has the highest reported means for Recall@10 ($33.97\%$) and MAP@10 ($18.58\%$), ahead of the closest baselines, SoftImpute and Shrunk-ItemKNN, by $0.27$ and $0.20$ percentage points, respectively. Shrunk-ItemKNN already improves both metrics over CoRated-ItemKNN. Mean imputation leads on NDCG@10 ($72.95\%$ versus $72.66\%$ for \method{}). The differences are small relative to variation across runs (Figure~\ref{fig:rs_10} and Table~\ref{tab:rs_10}).

\subsection{Ablations of conditioning and shrinkage}
\label{sec:results-ablation}
To disentangle the contributions of conditional-product estimation and covariance shrinkage to the performance of \method{}, we compare the full operator with two variants that modify these components individually.

\textbf{ConstantMoment} uses the same fitted moments as \method{} but adds a constant covariance correction to every incomplete term. It therefore changes the rule only when exactly one factor is observed. \textbf{NoShrink} retains the conditional rule and covariance bounds but sets $\lambda_\tau=0$ in Equation~\eqref{eq:tau-shrink}. Both variants use the same direct product targets and masks as \method{}.

\begin{figure}[t]
    \centering
    \includegraphics[width=\linewidth]{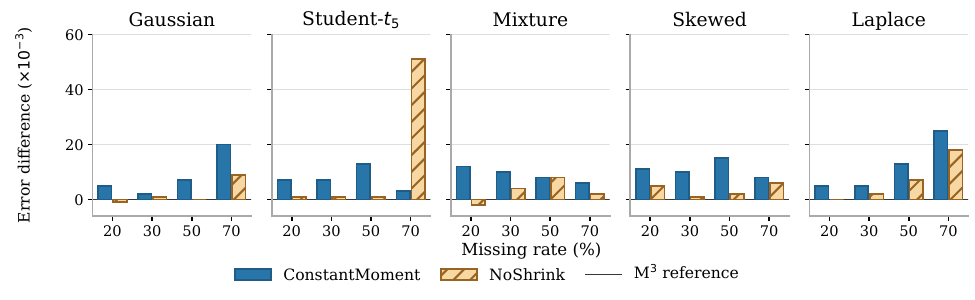}
    \caption{Direct-product ablations under MCAR. Each bar shows the variant's mean relative Frobenius error minus that of \method{}. Positive values favor \method{}. Table~\ref{tab:covariance-ablations} reports the means and standard deviations.}
    \label{fig:covariance-ablations}
\end{figure}

\begin{samepage}
Conditioning lowers the mean error relative to ConstantMoment in all 20 settings (Figure~\ref{fig:covariance-ablations} and Table~\ref{tab:covariance-ablations}), consistent with the known-moment comparison in Equation~\eqref{eq:constant-gain}. Shrinkage lowers the mean error in 16 settings and ties in two at the reported precision. It slightly increases errors on Gaussian and mixture data at $20\%$ missingness. Its largest observed benefit is on Student-$t_5$ at $70\%$ missingness, where the mean error falls from $0.424$ to $0.373$. 
\end{samepage}

\section{Conclusion}

\method{} estimates a realized matrix product by preserving the observed products and predicting the missing contributions of each row--column pair. Its Gaussian working model gives a closed-form rule and the same leading arithmetic order as standard multiplication. The oracle analysis explains why the observed factors can improve product prediction, and the experiments show where that benefit carries over to fitted products and downstream tasks. Despite these promising results, care should be taken when applying \method{} in settings with limited overlap, weak cross-factor dependence, or heterogeneous coordinates (Appendix~\ref{app:stress-tests}). These considerations motivate future work on estimators that share information across pairs or account for variation along the contracted dimension.




\FloatBarrier
\bibliography{references}
\bibliographystyle{tmlr}

\clearpage
\appendix
\raggedbottom
\section{Proofs}
\label{app:proofs}

\subsection{Proof of Proposition~\ref{prop:conditional-product}}

\begin{proof}
Fix an output pair $(i,j)$ and suppress the indices by writing $\mu_X=\mu_i^A$, $\mu_Y=\mu_j^B$, $v_X=v_i^A$, $v_Y=v_j^B$, and $\tau=\tau_{ij}$. Under Assumption~\ref{assum:Gauss},
\begin{equation}
(X_k,Y_k)^\top\sim\mathcal N_2\left((\mu_X,\mu_Y)^\top,\begin{pmatrix}v_X&\tau\\ \tau&v_Y\end{pmatrix}\right).
\end{equation}
Because the observation masks are independent of $(X_k,Y_k)$, conditioning on a missingness pattern does not alter the distribution of the underlying variables. We consider the four possible patterns separately.

If $k\in\mathcal I^{11}_{ij}$, both $X_k$ and $Y_k$ are observed and hence $X_kY_k$ is $\sigma(O_k)$-measurable. Therefore,
\begin{equation}
\E[X_kY_k\mid O_k]=X_kY_k.
\end{equation}

If $k\in\mathcal I^{10}_{ij}$, $X_k$ is observed whereas $Y_k$ is missing. The conditional distribution of a component of a bivariate Gaussian gives
\begin{equation}
Y_k\mid X_k\sim\mathcal N\left(\mu_Y+\frac{\tau}{v_X}(X_k-\mu_X),\,v_Y-\frac{\tau^2}{v_X}\right).
\end{equation}
Since $X_k$ is observed,
\begin{equation}
\E[X_kY_k\mid O_k]=X_k\E[Y_k\mid X_k]=X_k\left[\mu_Y+\frac{\tau}{v_X}(X_k-\mu_X)\right].
\end{equation}
Similarly, if $k\in\mathcal I^{01}_{ij}$, then
\begin{equation}
X_k\mid Y_k\sim\mathcal N\left(\mu_X+\frac{\tau}{v_Y}(Y_k-\mu_Y),\,v_X-\frac{\tau^2}{v_Y}\right),
\end{equation}
and consequently
\begin{equation}
\E[X_kY_k\mid O_k]=Y_k\E[X_k\mid Y_k]=Y_k\left[\mu_X+\frac{\tau}{v_Y}(Y_k-\mu_Y)\right].
\end{equation}

Finally, if $k\in\mathcal I^{00}_{ij}$, neither variable is observed. Independence between the mask and the underlying values implies that conditioning on this pattern provides no information about $(X_k,Y_k)$. Thus,
\begin{equation}
\E[X_kY_k\mid O_k]=\E[X_kY_k]=\E[X_k]\E[Y_k]+\Cov(X_k,Y_k)=\mu_X\mu_Y+\tau.
\end{equation}
Restoring the original notation yields exactly Equation~\eqref{eq:gaussian-contribution}.
\end{proof}

\subsection{Proof of Proposition~\ref{thm:moment-estimation}}

\begin{proof}
Fix $(i,j)$ and let $n_i^A=|\mathcal O_i^A|$ and $n_j^B=|\mathcal O_j^B|$. Since the observation masks are independent of the underlying values, conditional on the observed index sets, $\{A_{ik}:k\in\mathcal O_i^A\}$ are observations from $\mathcal N(\mu_i^A,v_i^A)$ and $\{B_{kj}:k\in\mathcal O_j^B\}$ are observations from $\mathcal N(\mu_j^B,v_j^B)$. The marginal log-likelihood for the $A$-entries, up to an additive constant, is
\begin{equation}
\ell_A(\mu,v)=-\frac{n_i^A}{2}\log v-\frac{1}{2v}\sum_{k\in\mathcal O_i^A}(A_{ik}-\mu)^2.
\end{equation}
Differentiation with respect to $\mu$ gives
\begin{equation}
\frac{\partial\ell_A}{\partial\mu}=\frac{1}{v}\sum_{k\in\mathcal O_i^A}(A_{ik}-\mu),
\end{equation}
so the stationary point satisfies
\begin{equation}
\widehat\mu_i^A=\frac{1}{n_i^A}\sum_{k\in\mathcal O_i^A}A_{ik}.
\end{equation}
Substituting $\widehat\mu_i^A$ and differentiating with respect to $v$ gives
\begin{equation}
\frac{\partial\ell_A}{\partial v}=-\frac{n_i^A}{2v}+\frac{1}{2v^2}\sum_{k\in\mathcal O_i^A}(A_{ik}-\widehat\mu_i^A)^2,
\end{equation}
and hence
\begin{equation}
\widehat v_i^A=\frac{1}{n_i^A}\sum_{k\in\mathcal O_i^A}(A_{ik}-\widehat\mu_i^A)^2.
\end{equation}
The same calculation applied to the observed entries of $B$ yields
\begin{equation}
\widehat\mu_j^B=\frac{1}{n_j^B}\sum_{k\in\mathcal O_j^B}B_{kj},\qquad \widehat v_j^B=\frac{1}{n_j^B}\sum_{k\in\mathcal O_j^B}(B_{kj}-\widehat\mu_j^B)^2.
\end{equation}

It remains to characterize the plug-in estimator of $\tau_{ij}$. For compactness, write $a=\widehat v_i^A$, $b=\widehat v_j^B$, $S_A=S_{ij}^A$, $S_B=S_{ij}^B$, $S_{AB}=S_{ij}^{AB}$, $m=m_{ij}$, and let $t$ denote a candidate value of $\tau_{ij}$. For each jointly observed pair, the covariance matrix is
\begin{equation}
\Sigma(t)=\begin{pmatrix}a&t\\ t&b\end{pmatrix},\qquad |\Sigma(t)|=ab-t^2.
\end{equation}
After fixing the marginal estimates, the joint Gaussian log-likelihood of the $m$ complete pairs, up to terms independent of $t$, is therefore
\begin{equation}
\ell(t)=-\frac{m}{2}\log(ab-t^2)-\frac{bS_A+aS_B-2tS_{AB}}{2(ab-t^2)}.
\end{equation}
Let $D(t)=ab-t^2$. Direct differentiation gives
\begin{equation}
\ell'(t)=-\frac{mt^3-S_{AB}t^2+(bS_A+aS_B-mab)t-abS_{AB}}{(ab-t^2)^2}.
\end{equation}
For every interior feasible point $|t|<(1-\epsilon)\sqrt{ab}$, we have $ab-t^2>0$. Hence an interior maximizer must satisfy $\ell'(t)=0$, which is equivalent to
\begin{equation}
mt^3-S_{AB}t^2+(bS_A+aS_B-mab)t-abS_{AB}=0.
\end{equation}
Restoring the original notation gives
\begin{equation}
m_{ij}t^3-S_{ij}^{AB}t^2+\left(\widehat v_j^BS_{ij}^A+\widehat v_i^AS_{ij}^B-m_{ij}\widehat v_i^A\widehat v_j^B\right)t-\widehat v_i^A\widehat v_j^BS_{ij}^{AB}=0,
\end{equation}
which is precisely Equation~\eqref{eq:covariance-cubic}. Therefore every interior maximizer of the plug-in likelihood must be a feasible real root of $p_{ij}(t)$.
\end{proof}

\subsection{Proof of \texorpdfstring{\Cref{thm:oracle}}{Oracle Optimality}}

\begin{proof}
Fix $(i,j)$ and define $Z_k=X_kY_k$, so that $C_{ij}=\sum_{k=1}^d Z_k$. Since $\E[Z_k^2]=\E[X_k^2Y_k^2]<\infty$, we have
\begin{equation}
\E[C_{ij}^2]=\E\left[\left(\sum_{k=1}^dZ_k\right)^2\right]\le d\sum_{k=1}^d\E[Z_k^2]<\infty,
\end{equation}
and thus $C_{ij}\in L^2$.

Let $\mathcal F_{ij}=\sigma(O_1,\ldots,O_d)$. By Assumption~\ref{ass:pair-local}, the tuples $(X_k,Y_k,M^A_{ik},M^B_{kj})$ are independent across $k$. Consequently, $(Z_k,O_k)$ is independent of $\{O_\ell:\ell\neq k\}$. It follows that conditioning additionally on the observations from other coordinates does not change the conditional expectation of $Z_k$:
\begin{equation}
\E[Z_k\mid\mathcal F_{ij}]=\E[Z_k\mid O_1,\ldots,O_d]=\E[Z_k\mid O_k].
\end{equation}
Using linearity of conditional expectation,
\begin{equation}
\E[C_{ij}\mid\mathcal F_{ij}]=\sum_{k=1}^d\E[Z_k\mid\mathcal F_{ij}]=\sum_{k=1}^d\E[Z_k\mid O_k]=\widetilde C_{ij}.
\end{equation}
This proves Equation~\eqref{eq:oracle-conditional}.

To establish optimality, let $T$ be any square-integrable $\mathcal F_{ij}$-measurable estimator. Write
\begin{equation}
C_{ij}-T=(C_{ij}-\widetilde C_{ij})+(\widetilde C_{ij}-T).
\end{equation}
Squaring and taking expectations gives
\begin{equation}
\E[(C_{ij}-T)^2]=\E[(C_{ij}-\widetilde C_{ij})^2]+\E[(\widetilde C_{ij}-T)^2]+2\E[(C_{ij}-\widetilde C_{ij})(\widetilde C_{ij}-T)].
\end{equation}
Since both $\widetilde C_{ij}$ and $T$ are $\mathcal F_{ij}$-measurable and $\widetilde C_{ij}=\E[C_{ij}\mid\mathcal F_{ij}]$, the cross term vanishes:
\begin{align}
\E[(C_{ij}-\widetilde C_{ij})(\widetilde C_{ij}-T)]&=\E\left[\E[(C_{ij}-\widetilde C_{ij})(\widetilde C_{ij}-T)\mid\mathcal F_{ij}]\right]\\
&=\E\left[(\widetilde C_{ij}-T)\E[C_{ij}-\widetilde C_{ij}\mid\mathcal F_{ij}]\right]=0.
\end{align}
Therefore,
\begin{equation}
\E[(C_{ij}-T)^2]=\E[(C_{ij}-\widetilde C_{ij})^2]+\E[(\widetilde C_{ij}-T)^2]\ge\E[(C_{ij}-\widetilde C_{ij})^2],
\end{equation}
which proves Equation~\eqref{eq:oracle-risk}. Equality holds if and only if $\E[(\widetilde C_{ij}-T)^2]=0$, equivalently $T=\widetilde C_{ij}$ almost surely. Hence $\widetilde C_{ij}$ is the unique, up to almost-sure equality, minimum-MSE estimator among all square-integrable estimators measurable with respect to $\mathcal F_{ij}$.
\end{proof}

\subsection{Proof of \texorpdfstring{\Cref{thm:gain}}{MSE Reduction}}

\begin{proof}
Fix a coordinate $k$ and write $X=X_k$, $Y=Y_k$, $Z=XY$, $\mu_X=\mu_i^A$, $\mu_Y=\mu_j^B$, $v_X=v_i^A$, $v_Y=v_j^B$, and $\tau=\tau_{ij}$. For a pattern $(a,b)\in\{0,1\}^2$, let $E_{ab}=\{M^A_{ik}=a,M^B_{kj}=b\}$. By Assumption~\ref{assum:Gauss}, the masks are independent of $(X_k,Y_k)$, so conditioning on $E_{ab}$ does not alter their Gaussian distribution.

Within each pattern, $\psi^\star(O_k)=\E[Z\mid O_k]$. Hence, for any $\sigma(O_k)$-measurable rule $\psi$, the conditional-expectation orthogonality identity gives
\begin{equation}
\E[(Z-\psi)^2\mid E_{ab}]=\E[(Z-\psi^\star)^2\mid E_{ab}]+\E[(\psi^\star-\psi)^2\mid E_{ab}].
\end{equation}
Indeed, the cross term vanishes because
\begin{equation}
\E[(Z-\psi^\star)(\psi^\star-\psi)\mid E_{ab}]=\E\left[(\psi^\star-\psi)\E[Z-\psi^\star\mid O_k]\mid E_{ab}\right]=0.
\end{equation}
Taking $\psi=\psi_0$ therefore yields
\begin{equation}
\MSE_{ab}(\psi_0)-\MSE_{ab}(\psi^\star)=\E[(\psi^\star-\psi_0)^2\mid E_{ab}].
\label{eq:proof-risk-gap}
\end{equation}

For $(a,b)=(1,1)$, both rules equal the exactly observed product $XY$, and therefore the difference is zero.

For $(a,b)=(1,0)$, Proposition~\ref{prop:conditional-product} gives
\begin{equation}
\psi^\star=X\left[\mu_Y+\frac{\tau}{v_X}(X-\mu_X)\right],\qquad \psi_0=X\mu_Y,
\end{equation}
so
\begin{equation}
\psi^\star-\psi_0=\frac{\tau}{v_X}X(X-\mu_X).
\end{equation}
Let $U=X-\mu_X$. Since $U\sim\mathcal N(0,v_X)$, its Gaussian moments satisfy $\E[U^2]=v_X$, $\E[U^3]=0$, and $\E[U^4]=3v_X^2$. Consequently,
\begin{align}
\E[X^2(X-\mu_X)^2]&=\E[(\mu_X+U)^2U^2]\\
&=\mu_X^2\E[U^2]+2\mu_X\E[U^3]+\E[U^4]=\mu_X^2v_X+3v_X^2.
\end{align}
Using Equation~\eqref{eq:proof-risk-gap},
\begin{equation}
\MSE_{10}(\psi_0)-\MSE_{10}(\psi^\star)=\frac{\tau^2}{v_X^2}\left(\mu_X^2v_X+3v_X^2\right)=\tau^2\left(3+\frac{\mu_X^2}{v_X}\right).
\end{equation}

For $(a,b)=(0,1)$, the same argument with $X$ and $Y$ interchanged gives
\begin{equation}
\psi^\star-\psi_0=\frac{\tau}{v_Y}Y(Y-\mu_Y).
\end{equation}
Writing $V=Y-\mu_Y\sim\mathcal N(0,v_Y)$ and using $\E[V^2]=v_Y$, $\E[V^3]=0$, and $\E[V^4]=3v_Y^2$ yields
\begin{equation}
\MSE_{01}(\psi_0)-\MSE_{01}(\psi^\star)=\tau^2\left(3+\frac{\mu_Y^2}{v_Y}\right).
\end{equation}

Finally, for $(a,b)=(0,0)$,
\begin{equation}
\psi^\star=\mu_X\mu_Y+\tau,\qquad \psi_0=\mu_X\mu_Y,
\end{equation}
and therefore
\begin{equation}
\MSE_{00}(\psi_0)-\MSE_{00}(\psi^\star)=\E[(\psi^\star-\psi_0)^2\mid E_{00}]=\tau^2.
\end{equation}
Restoring the original parameters $\mu_i^A,\mu_j^B,v_i^A,v_j^B,\tau_{ij}$ proves Equation~\eqref{eq:exact-gain}. Since $v_i^A>0$ and $v_j^B>0$, every gain associated with an incomplete pattern is strictly positive whenever $\tau_{ij}\neq0$. In the centered case $\mu_i^A=\mu_j^B=0$, the three gains reduce to $3\tau_{ij}^2$, $3\tau_{ij}^2$, and $\tau_{ij}^2$, respectively.
\end{proof}


\subsection{Risk of a constant covariance correction}
\label{app:proof-constant}
Under the Gaussian working model, suppress the pair indices and write $\mu_X=\mu_i^A$, $v_X=v_i^A$, and $\tau=\tau_{ij}$. In the one-sided pattern $(1,0)$, the oracle and constant-correction rules differ by
\[
\psi^\star(O_k)-\psi_{\mathrm{const}}(O_k)
=\tau\left(\frac{X_k(X_k-\mu_X)}{v_X}-1\right).
\]
Conditional-expectation orthogonality gives the difference in MSE as the expected square of this expression within the pattern. Value-independent observation leaves the marginal law of $X_k$ unchanged. Let $U=X_k-\mu_X$. Because $\E[U^2]=v_X$, $\E[U^3]=0$, and $\E[U^4]=3v_X^2$,
\[
\E\left[\frac{X_k(X_k-\mu_X)}{v_X}\right]=1,\qquad
\E\left[\left(\frac{X_k(X_k-\mu_X)}{v_X}-1\right)^2\right]
=2+\frac{\mu_X^2}{v_X}.
\]
This proves Equation~\eqref{eq:constant-gain}. The result for $(0,1)$ follows by interchanging $X$ and $Y$.

\subsection{Risk with an estimated covariance}
\label{app:proof-covariance-risk}
With the marginal moments fixed, collecting the covariance terms in Equation~\eqref{eq:gaussian-contribution} gives Equation~\eqref{eq:covariance-sensitivity}. Both $H_{ij}$ and $\widehat\tau_{ij}$ are $\mathcal F_{ij}$-measurable. Under the stated assumptions, $C_{ij}-\widetilde C_{ij}(\tau_{ij})$ is orthogonal to every square-integrable $\mathcal F_{ij}$-measurable random variable by Theorem~\ref{thm:oracle}. For the estimated covariance this yields
\[
\E[(C_{ij}-\widetilde C_{ij}(\widehat\tau_{ij}))^2]
=
\E[(C_{ij}-\widetilde C_{ij}(\tau_{ij}))^2]
+\E[H_{ij}^2(\widehat\tau_{ij}-\tau_{ij})^2].
\]
Using $t=0$ in the same identity gives the risk of the zero-dependence rule, with additional risk $\tau_{ij}^2\E[H_{ij}^2]$ above the oracle. Subtracting gives Equation~\eqref{eq:covariance-risk}. The argument allows the covariance to be estimated from the same observed pair used in the prediction.

\section{Experimental Details}
\label{app:experiments}




\subsection{Implementation of \texorpdfstring{\method}{M3}}
\label{app:m3-implementation}

The full \method{} operator follows Algorithm~\ref{alg:m3} with a fixed configuration across all applicable experiments. NoShrink changes only the shrinkage parameter (Section~\ref{sec:results-ablation}).

The covariance stabilization follows Equations~\eqref{eq:tau-shrink}--\eqref{eq:tau-clip}, with $\lambda_\tau=10$ and $\epsilon=10^{-5}$ for the standard operator. The implementation floors marginal variances at $10^{-10}$ and uses zero slope for a margin at the floor. If a row or column has no observations, it backs off to the pooled moments of its operand (with mean zero and variance one if the entire operand is unobserved). No model training, validation set, or dataset-specific hyperparameter search is used for \method{}.

\subsection{Baseline Configurations}
\label{app:baselines}

All competing methods use a single fixed configuration across all applicable datasets, missing rates, and random seeds. Table~\ref{tab:baseline-config} summarizes the method configurations used across the experiments.

\begin{table}[H]
\centering
\caption{Method configurations used across all experiments.}
\label{tab:baseline-config}
\small
\setlength{\tabcolsep}{5pt}
\begin{tabular}{lp{0.76\textwidth}}
\toprule
Method & Configuration\\
\midrule

Mean
& Mean imputation using all observed entries of the corresponding marginal vector.  \\

KNNI
& $5$ neighbors with distance weighting and the default \texttt{nan\_euclidean} distance. Implemented using scikit-learn's \texttt{KNNImputer}~\citep{pedregosa2011scikit}. \\

SoftImpute
& Maximum $100$ iterations and convergence tolerance $10^{-5}$. Implemented via fancyimpute~\citep{fancyimpute}. \\

GAIN
& Hyperparameters follow the authors' official implementation~\citep{gain_github}. \\

PICA
& The window size recommended by the authors is $\min(p,7)$~\citep{vo2026pica}. Implemented via the authors' official implementation~\citep{pica_github}. \\

XGBI
& Chained \texttt{IterativeImputer} with an XGBoost regressor using $100$ trees, maximum depth $3$, learning rate $0.05$, subsampling rate $0.9$, column-subsampling rate $0.9$, and $5$ imputation rounds~\citep{deng2024multiple}. \\

MIWAE
& Hyperparameters follow the configuration of the authors' official implementation~\citep{miwae_github}. \\

Pairwise-PSD
& Pairwise covariance estimation from jointly observed entries followed by projection onto the positive-semidefinite cone; no tuned hyperparameters. \\

DPER
& No tuned hyperparameters. Implemented via the authors' official implementation~\citep{dper_github}. \\

EC-IID
& No tuned hyperparameters. Implemented via the authors' official implementation~\citep{eciid_github}. \\

HeteroPCA
& Hyperparameters follow the configuration of the HeteroPCA.jl implementation~\citep{heteropca_github}. \\

IPW
& Cross-view baseline. Jointly observed products are divided by the joint observation probability under independent MCAR, then normalized by $n$ as in Equation~\eqref{eq:ipw-cross-product}. \\

PPCA-EM
& Our implementation of probabilistic PCA with expectation--maximization~\citep{palummo2024functional}, using at most $100$ EM iterations, convergence tolerance $10^{-5}$, and variance floor $10^{-6}$. \\

CoRated-ItemKNN
& Co-rated cosine similarity on bias-corrected residuals, with no similarity shrinkage and the top $10$ neighbors retained by absolute similarity~\citep{sarwar2001item}. \\

Shrunk-ItemKNN
& Co-rated cosine similarity on bias-corrected residuals with overlap shrinkage
$\frac{n_{ij}}{n_{ij}+50}$, retaining the top $10$ neighbors by absolute similarity~\citep{koren2021advances}. \\

\method{}
& $\lambda_\tau=10$, $\epsilon=10^{-5}$. \\

\bottomrule
\end{tabular}
\end{table}

\subsection{Synthetic Data Generation}
\label{app:synthetic}

For each random seed, row- and column-specific loadings are sampled as
\begin{equation}
a_i \sim \mathrm{Unif}(0.4,1)\sqrt{\rho},
\qquad
b_j \sim \mathrm{Unif}(0.4,1)\sqrt{\rho},
\end{equation}
with $\rho=0.75$. Row and column means are independently sampled as
$\mu_i^A,\mu_j^B\sim\mathcal N(0,0.7^2)$. The same latent coordinate is shared between the corresponding rows of $\mathbf A$ and columns of $\mathbf B$, inducing nonzero cross-factor dependence. After generating centered variables $\widetilde A_{ik}$ and $\widetilde B_{kj}$ as described below, the final operands are
\begin{equation}
A_{ik}=\mu_i^A+\widetilde A_{ik},
\qquad
B_{kj}=\mu_j^B+\widetilde B_{kj}.
\end{equation}

The benchmark considers five data-generating distributions.

\begin{enumerate}[leftmargin=*]

\item \textbf{Gaussian.}
For each shared coordinate $k$, let
$Z_k,\varepsilon_{ik}^A,\varepsilon_{kj}^B\overset{\mathrm{i.i.d.}}{\sim}\mathcal N(0,1)$.
We generate
\begin{equation}
\widetilde A_{ik}
=
a_i Z_k+\sqrt{1-a_i^2}\,\varepsilon_{ik}^A,
\qquad
\widetilde B_{kj}
=
b_j Z_k+\sqrt{1-b_j^2}\,\varepsilon_{kj}^B.
\end{equation}
Thus, each centered marginal has unit variance and
$\Cov(\widetilde A_{ik},\widetilde B_{kj})=a_i b_j$.

\item \textbf{Student-$t_5$.}
We first construct the same correlated Gaussian variables as above and then apply a common random scale
\begin{equation}
S_k=\sqrt{\frac{3}{Q_k}},
\qquad
Q_k\sim\chi^2_5,
\end{equation}
giving
\begin{equation}
\widetilde A_{ik}
=
S_k\left(
a_i Z_k+\sqrt{1-a_i^2}\,\varepsilon_{ik}^A
\right),
\qquad
\widetilde B_{kj}
=
S_k\left(
b_j Z_k+\sqrt{1-b_j^2}\,\varepsilon_{kj}^B
\right).
\end{equation}
The factor $3=5-2$ normalizes the marginal variances to one.

\item \textbf{Shifted Gaussian mixture.}
For each coordinate, we sample
$C_k\in\{-1,1\}$ with
$\Pp(C_k=-1)=0.55$ and
$\Pp(C_k=1)=0.45$, and define
\begin{equation}
Z_k^{\mathrm{mix}}=Z_k+1.5C_k.
\end{equation}
The preliminary variables are then generated as
\begin{equation}
A_{ik}^{(0)}
=
a_iZ_k^{\mathrm{mix}}
+\sqrt{1-a_i^2}\,\varepsilon_{ik}^A,
\qquad
B_{kj}^{(0)}
=
b_jZ_k^{\mathrm{mix}}
+\sqrt{1-b_j^2}\,\varepsilon_{kj}^B.
\end{equation}
Each generated row of $\mathbf A$ and column of $\mathbf B$ is subsequently standardized over the shared coordinate dimension to zero empirical mean and unit empirical variance before adding $\mu_i^A$ and $\mu_j^B$.

\item \textbf{Skewed.}
Starting from $Z_k\sim\mathcal N(0,1)$, we construct a positively skewed latent variable by
\begin{equation}
Z_k^{\mathrm{skew}}
=
\operatorname{Std}\!\left[\exp(0.7Z_k)\right],
\end{equation}
where $\operatorname{Std}[\cdot]$ denotes empirical standardization to zero mean and unit variance over the $d$ shared coordinates. We then generate
\begin{equation}
\widetilde A_{ik}
=
a_iZ_k^{\mathrm{skew}}
+\sqrt{1-a_i^2}\,\varepsilon_{ik}^A,
\qquad
\widetilde B_{kj}
=
b_jZ_k^{\mathrm{skew}}
+\sqrt{1-b_j^2}\,\varepsilon_{kj}^B.
\end{equation}

\item \textbf{Laplace.}
The shared latent variable and independent noise terms are sampled from centered Laplace distributions and rescaled to unit variance:
\begin{equation}
L_k,\eta_{ik}^A,\eta_{kj}^B
\overset{\mathrm{i.i.d.}}{\sim}
\frac{1}{\sqrt{2}}\operatorname{Laplace}(0,1).
\end{equation}
The centered variables are
\begin{equation}
\widetilde A_{ik}
=
a_iL_k+\sqrt{1-a_i^2}\,\eta_{ik}^A,
\qquad
\widetilde B_{kj}
=
b_jL_k+\sqrt{1-b_j^2}\,\eta_{kj}^B.
\end{equation}

\end{enumerate}

The complete operands are generated first and then independently masked under MCAR as described in Section~\ref{sec:exp-setup}.

\subsection{Self-Product Tasks}
\label{app:self-details}
For each dataset, the complete numerical matrix is denoted by
$\mathbf X\in\R^{n\times p}$. The centered matrix is $\mathbf X_c = \mathbf X-\mathbf 1_n\bar{\mathbf x}^{\top},$ and the oracle second-order target is the centered Gram matrix $\mathbf G = \mathbf X_c^{\top}\mathbf X_c.$

For Gram recovery, performance is measured by
\begin{equation}
E_{\mathrm{Gram}}
=
\frac{\|\widehat{\mathbf G}-\mathbf G\|_F}
{\|\mathbf G\|_F}.
\label{eq:gram-error}
\end{equation}

For PCA, let $\lambda_1\ge\lambda_2$ denote the two leading eigenvalues obtained from the complete-data second-order matrix, and let
$\widehat\lambda_1,\widehat\lambda_2$ denote their estimates. We report
\begin{equation}
E_{\mathrm{PCA}}
=
\frac{
\|(\widehat\lambda_1,\widehat\lambda_2)^\top
-
(\lambda_1,\lambda_2)^\top\|_2
}{
\|(\lambda_1,\lambda_2)^\top\|_2
}.
\label{eq:pca-error}
\end{equation}

\subsection{Cross-View PLS Setup}
\label{app:pls-details}

The PLS benchmark evaluates recovery of a genuine cross-view product. For paired views
$\mathbf X\in\R^{n\times p}$ and
$\mathbf Y\in\R^{n\times q}$,
the complete-data target is
\begin{equation}
\mathbf S_{XY}
=
\frac{1}{n}\mathbf X_c^\top\mathbf Y_c.
\end{equation}

The benchmark uses fixed two-view feature partitions. For Diamonds, $\mathbf X$ contains carat and the physical dimensions $(x,y,z)$, whereas $\mathbf Y$ contains depth, table, and price. For Breast Cancer, $\mathbf X$ contains the ten ``mean'' diagnostic measurements and $\mathbf Y$ contains the ten ``worst'' diagnostic measurements. Gapminder uses year and population as $\mathbf X$, and life expectancy and GDP per capita as $\mathbf Y$. Seals uses latitude and longitude as $\mathbf X$, and longitudinal and latitudinal displacement as $\mathbf Y$.

The features in each view are standardized before evaluating the cross-view product. The two views are then independently masked at the same missing rate, and identical masks are used across competing methods within each random seed.

Imputation methods reconstruct the concatenated incomplete matrix
$[\mathbf X,\mathbf Y]$ before extracting the two views and forming
$\widehat{\mathbf S}_{XY}$. In contrast, \method{} directly estimates $\mathbf X_c^\top\mathbf Y_c$ from the incomplete views, which is then divided by $n$ to obtain $\widehat{\mathbf S}_{XY}$.

For a feature pair $(a,b)$ and missing rates $q_X,q_Y$, independent MCAR gives the joint observation probability $\pi=(1-q_X)(1-q_Y)$. With observation masks $\mathbf M^X$ and $\mathbf M^Y$, the entrywise IPW estimator is
\begin{equation}
 \widehat S^{\mathrm{IPW}}_{ab}
 = \frac{1}{n\pi}
   \sum_{k:\,M^X_{ka}=M^Y_{kb}=1}X_{c,ka}Y_{c,kb}.
 \label{eq:ipw-cross-product}
\end{equation}
Unbiasedness over the masks holds entrywise. The singular values are nonlinear functions of the estimated entries.

Let $\sigma_1\ge\sigma_2$ denote the two leading singular values of the complete cross-product and
$\widehat\sigma_1,\widehat\sigma_2$ their estimates. PLS spectral recovery is measured by
\begin{equation}
E_{\mathrm{PLS}}
=
\frac{
\|(\widehat\sigma_1,\widehat\sigma_2)^\top
-
(\sigma_1,\sigma_2)^\top\|_2
}{
\|(\sigma_1,\sigma_2)^\top\|_2
}.
\label{eq:pls-error}
\end{equation}

\subsection{Recommendation Setup}
\label{app:rs-details}

The Jester data selection, holdout protocol, and item-similarity estimators are described in Section~\ref{sec:exp-rs}.

All methods subsequently use exactly the same bias-corrected ItemKNN ranking procedure. Let $\mu$, $b_u$, and $b_j$ denote the global, user, and item biases estimated from the observed training ratings, and let
$z_{u\ell}=R_{u\ell}-(\mu+b_u+b_\ell)$
be the corresponding observed residual. The estimated item--item product is converted to cosine similarities, and for each candidate item $j$ only the $10$ neighbors with largest absolute similarity are retained. The ranking score is
\begin{equation}
s_{uj}
=
\mu+b_u+b_j
+
\frac{
\sum_{\ell\in O_u\cap\mathcal N_j}
z_{u\ell}\,\widehat w_{j\ell}
}{
\sum_{\ell\in O_u\cap\mathcal N_j}
|\widehat w_{j\ell}|
},
\label{eq:rs-score}
\end{equation}
where $O_u$ is the set of observed training items for user $u$, $\mathcal N_j$ is the retained neighbor set of item $j$, and $\widehat w_{j\ell}$ is the estimated cosine similarity between items $j$ and $\ell$. The adjustment term is set to zero when its denominator is zero.

Ranking is evaluated over the held-out items of each user. For Recall and MAP, the top $25\%$ highest-rated held-out items for that user are treated as relevant. For NDCG, we retain graded relevance by rescaling each held-out Jester rating $r_{uj}\in[-10,10]$ to $(r_{uj}+10)/20$. We report NDCG@10, Recall@10, and MAP@10 using the same held-out entries and candidate sets for every method. Higher values indicate better recommendation performance.

\subsection{Runtime Measurement}
\label{app:runtime}

Runtime is measured as the end-to-end wall-clock time required to obtain the product estimate from the already-masked input matrices. For imputation-based methods, the reported time includes imputation of both operands followed by ordinary matrix multiplication. For \method{}, it includes marginal-moment estimation, pair-local dependence estimation, covariance stabilization, and construction of the final product estimate.

Data generation, missing-mask construction, complete-data target computation, evaluation metrics, and result serialization are excluded from the timing. Wall-clock time is measured using Python's \texttt{time.perf\_counter()}.


\section{Complete Numerical Results}
\label{app:results}
\label{app:add-results}

This appendix first reports the simulation results (Appendices~\ref{app:direct-results}--\ref{app:ablation-results}), followed by the real-data results (Appendices~\ref{app:gram-results}--\ref{app:rs-results}).


\subsection{\texorpdfstring{\Cref{tab:direct-multiplication}: }{}Direct Matrix Multiplication}
\label{app:direct-results}

\begin{table}[!htbp]
\centering
\caption{Relative Frobenius error of direct matrix multiplication under five distributions and MCAR. The missing rate is denoted by mr. Sample standard deviations are shown as subscripts with leading zeros omitted. Bold marks the lowest mean error.}
\label{tab:direct-multiplication}
\scriptsize
\setlength{\tabcolsep}{3pt}
\resizebox{\textwidth}{!}{\input{tables/direct_multiplication}}
\end{table}
At $70\%$ missingness, the mean errors of \method{} are $0.346$, $0.373$, $0.293$, $0.385$, and $0.352$ for Gaussian, Student-$t_5$, mixture, skewed, and Laplace data, respectively.

\subsection{\texorpdfstring{\Cref{tab:simulation1}: }{}Joint Scaling under Gaussian Data}
\label{app:joint-scaling}

\begin{table}[!htbp]
\centering
\caption{Joint scaling under Gaussian data and $50\%$ MCAR missingness. We consider S1 $(r,d,s)=(16,256,16)$, S2 $(32,512,32)$, S3 $(64,1024,64)$, and S4 $(128,2048,128)$. For each setting, the first row reports relative Frobenius error and the second reports runtime in seconds. Standard deviations are shown as subscripts with leading zeros omitted. Lower is better for both metrics; bold indicates the lowest mean error.}
\label{tab:simulation1}
\scriptsize
\setlength{\tabcolsep}{3pt}
\resizebox{\textwidth}{!}{\input{tables/simulation1.tex}}
\end{table}

\method{} achieves the lowest mean error in S1--S3 ($0.208$, $0.110$, and $0.072$), approximately $18$--$21\%$ below the strongest competing method. At S4, MIWAE achieves the lowest error ($0.053$ versus $0.064$ for \method{}). The runtime of \method{} increases from $0.001$ s in S1 to $0.035$ s in S4, compared with $7.636$ s for KNNI, $26.394$ s for MIWAE, $31.116$ s for PICA, and $51.197$ s for XGBI at S4.

\subsection{\texorpdfstring{\Cref{tab:simulation2}: }{}Inner-Dimension Scaling}
\label{app:inner-scaling}

\begin{table}[!htbp]
\centering
\caption{Inner-dimension scaling under Gaussian data and $50\%$ MCAR missingness. We fix $r=s=16$ and vary $d\in\{256,512,1024,2048,4096\}$. For each value of $d$, the first row reports relative Frobenius error and the second reports runtime in seconds. Standard deviations are shown as subscripts with leading zeros omitted. Lower is better for both metrics; bold indicates the lowest mean error. }
\label{tab:simulation2}
\scriptsize
\setlength{\tabcolsep}{3pt}
\resizebox{\textwidth}{!}{\input{tables/simulation2.tex}}
\end{table}

\method{} achieves the lowest mean error at every tested inner dimension. Its relative error reduction over the strongest competitor increases from approximately $21\%$ at $d=256$ to $59\%$ at $d=4096$. At the largest dimension, KNNI, PICA, and MIWAE require $7.122$, $11.171$, and $14.069$ s, respectively.

\subsection{\texorpdfstring{\Cref{tab:simulation3}: }{}Outer-Dimension Scaling}
\label{app:outer-scaling}

\begin{table}[!htbp]
\centering
\caption{Outer-dimension scaling under Gaussian data and $50\%$ MCAR missingness. We fix $d=1024$ and vary $r=s=p\in\{16,32,64,128\}$, so that the output matrix grows from $16\times16$ to $128\times128$ while the shared inner dimension remains fixed. For each value of $p$, the first row reports relative Frobenius error and the second reports runtime in seconds. Standard deviations are shown as subscripts with leading zeros omitted. Lower is better for both metrics; bold indicates the lowest mean error.}
\label{tab:simulation3}
\scriptsize
\setlength{\tabcolsep}{3pt}
\resizebox{\textwidth}{!}{\input{tables/simulation3.tex}}
\end{table}

For $p=16$, $32$, and $64$, the mean errors of \method{} are $0.090$, $0.087$, and $0.071$, representing reductions of approximately $34\%$, $7\%$, and $21\%$ relative to the strongest competitor. At $p=128$, KNNI, PICA, and XGBI require $1.337$, $25.800$, and $69.038$ s, respectively.

\subsection{\texorpdfstring{\Cref{tab:simulation4}: }{}Robustness under Student-\texorpdfstring{$t_5$}{t5} Data}
\label{app:student-scaling}

\begin{table}[!htbp]
\centering
\caption{Joint scaling under Student-$t_5$ data and $50\%$ MCAR missingness using the same four settings as the Gaussian joint-scaling experiment: S1 $(r,d,s)=(16,256,16)$, S2 $(32,512,32)$, S3 $(64,1024,64)$, and S4 $(128,2048,128)$. For each setting, the first row reports relative Frobenius error and the second reports runtime in seconds. Standard deviations are shown as subscripts with leading zeros omitted. Lower is better for both metrics; bold indicates the lowest mean error.}
\label{tab:simulation4}
\scriptsize
\setlength{\tabcolsep}{3pt}
\resizebox{\textwidth}{!}{\input{tables/simulation4.tex}}
\end{table}

Under Student-$t_5$ data, \method{} achieves the lowest mean error in S1--S3 ($0.209$, $0.177$, and $0.110$), compared with $0.281$, $0.180$, and $0.115$ for the strongest competing method. At S4, MIWAE achieves the lowest error ($0.083$ versus $0.090$ for \method{}). The runtime of \method{} increases from $0.001$ s in S1 to $0.032$ s in S4, where the competing methods, excluding mean imputation, require between $3.038$ s and $52.067$ s.

\subsection{Conditioning and Shrinkage Ablations}
\label{app:ablation-results}

\begin{table}[!htbp]
\centering
\caption{Relative Frobenius errors for the direct-product ablations under MCAR. Standard deviations are shown as subscripts with leading zeros omitted. Bold indicates the lowest mean error, including ties at the reported precision.}
\label{tab:covariance-ablations}
\small
\input{tables/covariance_ablations}
\end{table}

\FloatBarrier


\subsection{\texorpdfstring{\Cref{tab:gram-recovery}: }{}Gram Recovery}
\label{app:gram-results}

\begin{table}[!htbp]
\centering
\caption{Centered-Gram recovery on five real datasets under MCAR missingness. Relative Frobenius error is reported; lower is better. Here, mr denotes the missing rate, and standard deviations are shown as subscripts with leading zeros omitted. Bold indicates the lowest mean error.}
\label{tab:gram-recovery}
\scriptsize
\setlength{\tabcolsep}{3pt}
\resizebox{\textwidth}{!}{\input{tables/gram_recovery}}
\end{table}

On Economics, DPER achieves mean errors of $0.039$, $0.069$, and $0.087$ at $30\%$, $50\%$, and $70\%$ missingness, respectively, compared with $0.044$, $0.082$, and $0.129$ for \method{}.

\subsection{\texorpdfstring{\Cref{tab:pca-eigen}: }{}PCA Eigenvalue Recovery}
\label{app:pca-results}

\begin{table}[!htbp]
\centering
\caption{PCA eigenvalue recovery on five real datasets under MCAR missingness. Relative error of the two leading eigenvalues is reported; lower is better. Here, mr denotes the missing rate, and standard deviations are shown as subscripts with leading zeros omitted. Bold indicates the lowest mean error.}
\label{tab:pca-eigen}
\scriptsize
\setlength{\tabcolsep}{3pt}
\resizebox{\textwidth}{!}{\input{tables/pca_eigen}}
\end{table}

At $70\%$ missingness, the mean eigenvalue errors of \method{} are $0.080$, $0.062$, $0.065$, $0.086$, and $0.084$ on ANES96, Fair, RandHIE, Economics, and Texas Housing, respectively.

\subsection{\texorpdfstring{\Cref{tab:pls-singular}: }{}PLS Spectral Recovery}
\label{app:pls-results}

\begin{table}[!htbp]
\centering
\caption{PLS singular-value recovery on four real datasets under MCAR, including the IPW baseline. Entries report the mean relative error of the two leading singular values. The missing rate is denoted by mr. Standard deviations are shown as subscripts with leading zeros omitted. Bold marks the lowest mean error.}
\label{tab:pls-singular}
\scriptsize
\setlength{\tabcolsep}{3pt}
\resizebox{\textwidth}{!}{\input{tables/pls_singular}}
\end{table}

\subsection{\texorpdfstring{\Cref{tab:rs_10}: }{}Recommendation System}
\label{app:rs-results}

\begin{table}[!htbp]
\centering
\caption{Top-$K$ recommendation performance at $K=10$ on the Jester dataset with $50\%$ missing training entries. NDCG, Recall, and MAP are reported in percentages; higher is better. Standard deviations are shown as subscripts with leading zeros omitted. Bold indicates the highest mean value for each metric.}
\label{tab:rs_10}
\scriptsize
\setlength{\tabcolsep}{3pt}
\resizebox{\textwidth}{!}{\input{tables/rs_10}}
\end{table}

\FloatBarrier
\input{additional_experiments}

\end{document}

%% file: tables/direct_multiplication.tex
\begin{tabular}{@{}llrrrrrrrr@{}}
\toprule
Distribution & mr & Mean & KNNI & SoftImpute & GAIN & PICA & XGBI & MIWAE & M$^3$ \\
\midrule

Gaussian & 20\%
& $0.259_{.039}$
& $0.106_{.019}$
& $0.141_{.014}$
& $0.103_{.015}$
& $0.091_{.016}$
& $0.119_{.013}$
& $0.130_{.017}$
& $\mathbf{0.086}_{.014}$ \\
& 30\%
& $0.365_{.047}$
& $0.173_{.020}$
& $0.219_{.015}$
& $0.155_{.017}$
& $0.128_{.014}$
& $0.169_{.005}$
& $0.192_{.017}$
& $\mathbf{0.116}_{.011}$ \\
& 50\%
& $0.525_{.066}$
& $0.370_{.044}$
& $0.414_{.016}$
& $0.333_{.049}$
& $0.248_{.029}$
& $0.281_{.023}$
& $0.361_{.022}$
& $\mathbf{0.188}_{.017}$ \\
& 70\%
& $0.642_{.082}$
& $0.543_{.074}$
& $0.688_{.026}$
& $1.273_{.180}$
& $0.460_{.041}$
& $0.496_{.022}$
& $0.593_{.030}$
& $\mathbf{0.346}_{.047}$ \\

\addlinespace
Student-$t_5$ & 20\%
& $0.255_{.033}$
& $0.135_{.022}$
& $0.159_{.021}$
& $0.122_{.040}$
& $0.132_{.034}$
& $0.154_{.030}$
& $0.155_{.032}$
& $\mathbf{0.113}_{.032}$ \\
& 30\%
& $0.343_{.059}$
& $0.191_{.037}$
& $0.224_{.024}$
& $0.166_{.058}$
& $0.155_{.036}$
& $0.192_{.044}$
& $0.207_{.056}$
& $\mathbf{0.150}_{.038}$ \\
& 50\%
& $0.511_{.086}$
& $0.397_{.067}$
& $0.441_{.016}$
& $0.401_{.086}$
& $0.300_{.060}$
& $0.336_{.069}$
& $0.382_{.086}$
& $\mathbf{0.246}_{.054}$ \\
& 70\%
& $0.615_{.099}$
& $0.535_{.086}$
& $0.674_{.046}$
& $1.695_{.339}$
& $1.142_{1.073}$
& $0.487_{.076}$
& $0.561_{.060}$
& $\mathbf{0.373}_{.074}$ \\

\addlinespace
Mixture & 20\%
& $0.308_{.027}$
& $0.059_{.010}$
& $0.104_{.011}$
& $0.057_{.007}$
& $\mathbf{0.047}_{.006}$
& $0.100_{.003}$
& $0.102_{.010}$
& $0.056_{.008}$ \\
& 30\%
& $0.428_{.032}$
& $0.091_{.009}$
& $0.168_{.013}$
& $0.092_{.007}$
& $0.081_{.010}$
& $0.154_{.007}$
& $0.164_{.007}$
& $\mathbf{0.078}_{.007}$ \\
& 50\%
& $0.635_{.058}$
& $0.257_{.042}$
& $0.328_{.021}$
& $0.205_{.037}$
& $0.166_{.028}$
& $0.280_{.016}$
& $0.316_{.027}$
& $\mathbf{0.148}_{.018}$ \\
& 70\%
& $0.765_{.069}$
& $0.434_{.050}$
& $0.568_{.029}$
& $0.626_{.120}$
& $0.360_{.066}$
& $0.430_{.051}$
& $0.549_{.093}$
& $\mathbf{0.293}_{.030}$ \\

\addlinespace
Skewed & 20\%
& $0.272_{.054}$
& $0.113_{.028}$
& $0.146_{.015}$
& $\mathbf{0.100}_{.023}$
& $0.123_{.047}$
& $0.163_{.055}$
& $0.214_{.068}$
& $0.104_{.030}$ \\
& 30\%
& $0.371_{.064}$
& $0.178_{.038}$
& $0.224_{.024}$
& $0.153_{.027}$
& $0.163_{.057}$
& $0.218_{.062}$
& $0.286_{.081}$
& $\mathbf{0.138}_{.030}$ \\
& 50\%
& $0.535_{.085}$
& $0.384_{.067}$
& $0.431_{.024}$
& $0.333_{.072}$
& $0.269_{.059}$
& $0.331_{.055}$
& $0.455_{.069}$
& $\mathbf{0.218}_{.040}$ \\
& 70\%
& $0.648_{.097}$
& $0.563_{.094}$
& $0.708_{.030}$
& $1.101_{.113}$
& $0.517_{.114}$
& $0.534_{.073}$
& $0.636_{.067}$
& $\mathbf{0.385}_{.069}$ \\

\addlinespace
Laplace & 20\%
& $0.254_{.040}$
& $0.112_{.021}$
& $0.143_{.018}$
& $0.101_{.016}$
& $0.104_{.029}$
& $0.135_{.022}$
& $0.146_{.022}$
& $\mathbf{0.095}_{.014}$ \\
& 30\%
& $0.349_{.046}$
& $0.171_{.029}$
& $0.222_{.012}$
& $0.145_{.025}$
& $0.140_{.022}$
& $0.180_{.028}$
& $0.203_{.027}$
& $\mathbf{0.127}_{.018}$ \\
& 50\%
& $0.515_{.059}$
& $0.358_{.036}$
& $0.426_{.029}$
& $0.341_{.057}$
& $0.254_{.045}$
& $0.302_{.023}$
& $0.368_{.023}$
& $\mathbf{0.212}_{.029}$ \\
& 70\%
& $0.626_{.080}$
& $0.523_{.073}$
& $0.689_{.036}$
& $1.683_{.356}$
& $0.474_{.064}$
& $0.493_{.063}$
& $0.608_{.057}$
& $\mathbf{0.352}_{.054}$ \\

\bottomrule
\end{tabular}

%% file: tables/simulation1.tex
\begin{tabular}{@{}llrrrrrrrr@{}}
\toprule
Scale & Metric & Mean & KNNI & SoftImpute & GAIN & PICA & XGBI & MIWAE & M$^3$ \\
\midrule

S1 & Error
& $0.527_{.012}$
& $0.379_{.048}$
& $0.411_{.042}$
& $0.347_{.016}$
& $0.262_{.045}$
& $0.295_{.030}$
& $0.363_{.050}$
& $\mathbf{0.208}_{.043}$ \\
& Runtime
& $0.001_{.000}$
& $0.020_{.002}$
& $0.035_{.003}$
& $0.619_{.016}$
& $0.586_{.002}$
& $0.497_{.015}$
& $0.533_{.034}$
& $0.001_{.000}$ \\

\addlinespace
S2 & Error
& $0.501_{.013}$
& $0.248_{.005}$
& $0.287_{.004}$
& $0.299_{.027}$
& $0.233_{.007}$
& $0.219_{.010}$
& $0.134_{.005}$
& $\mathbf{0.110}_{.002}$ \\
& Runtime
& $0.002_{.000}$
& $0.105_{.005}$
& $0.183_{.005}$
& $0.741_{.016}$
& $2.144_{.018}$
& $2.684_{.070}$
& $1.732_{.030}$
& $0.002_{.000}$ \\

\addlinespace
S3 & Error
& $0.471_{.040}$
& $0.151_{.014}$
& $0.218_{.005}$
& $0.257_{.012}$
& $0.209_{.020}$
& $0.176_{.015}$
& $0.090_{.007}$
& $\mathbf{0.072}_{.006}$ \\
& Runtime
& $0.003_{.000}$
& $0.838_{.018}$
& $0.830_{.062}$
& $1.256_{.027}$
& $8.108_{.184}$
& $11.843_{.275}$
& $7.722_{.099}$
& $0.008_{.000}$ \\

\addlinespace
S4 & Error
& $0.484_{.041}$
& $0.102_{.007}$
& $0.195_{.002}$
& $0.102_{.005}$
& $0.210_{.017}$
& $0.164_{.014}$
& $\mathbf{0.053}_{.003}$
& $0.064_{.004}$ \\
& Runtime
& $0.011_{.001}$
& $7.636_{.278}$
& $1.248_{.040}$
& $1.651_{.094}$
& $31.116_{.207}$
& $51.197_{.189}$
& $26.394_{.206}$
& $0.035_{.001}$ \\

\bottomrule
\end{tabular}

%% file: tables/simulation2.tex
\begin{tabular}{@{}llrrrrrrrr@{}}
\toprule
$d$ & Metric & Mean & KNNI & SoftImpute & GAIN & PICA & XGBI & MIWAE & M$^3$ \\
\midrule

256 & Error
& $0.527_{.012}$
& $0.379_{.048}$
& $0.411_{.042}$
& $0.347_{.016}$
& $0.262_{.045}$
& $0.295_{.030}$
& $0.363_{.050}$
& $\mathbf{0.208}_{.043}$ \\
& Runtime
& $0.002_{.002}$
& $0.044_{.015}$
& $0.052_{.008}$
& $0.938_{.016}$
& $0.732_{.010}$
& $0.704_{.028}$
& $0.681_{.023}$
& $0.002_{.001}$ \\

\addlinespace
512 & Error
& $0.524_{.032}$
& $0.380_{.039}$
& $0.417_{.031}$
& $0.310_{.014}$
& $0.251_{.028}$
& $0.258_{.030}$
& $0.174_{.016}$
& $\mathbf{0.138}_{.018}$ \\
& Runtime
& $0.004_{.003}$
& $0.086_{.022}$
& $0.140_{.012}$
& $1.081_{.189}$
& $1.566_{.402}$
& $1.075_{.109}$
& $1.769_{.560}$
& $0.003_{.001}$ \\

\addlinespace
1024 & Error
& $0.518_{.049}$
& $0.379_{.038}$
& $0.389_{.017}$
& $0.267_{.047}$
& $0.233_{.022}$
& $0.243_{.022}$
& $0.137_{.013}$
& $\mathbf{0.090}_{.006}$ \\
& Runtime
& $0.004_{.002}$
& $0.346_{.030}$
& $0.448_{.035}$
& $1.089_{.014}$
& $3.046_{.055}$
& $1.222_{.024}$
& $3.893_{1.486}$
& $0.004_{.001}$ \\

\addlinespace
2048 & Error
& $0.523_{.056}$
& $0.387_{.038}$
& $0.392_{.012}$
& $0.273_{.029}$
& $0.235_{.020}$
& $0.233_{.019}$
& $0.134_{.010}$
& $\mathbf{0.072}_{.009}$ \\
& Runtime
& $0.005_{.000}$
& $2.198_{1.457}$
& $1.021_{.334}$
& $2.773_{1.545}$
& $5.659_{.444}$
& $1.562_{.356}$
& $7.625_{1.916}$
& $0.008_{.003}$ \\

\addlinespace
4096 & Error
& $0.516_{.055}$
& $0.395_{.040}$
& $0.384_{.019}$
& $0.258_{.036}$
& $0.225_{.023}$
& $0.228_{.027}$
& $0.122_{.018}$
& $\mathbf{0.050}_{.008}$ \\
& Runtime
& $0.008_{.002}$
& $7.122_{1.065}$
& $3.080_{2.157}$
& $3.630_{.480}$
& $11.171_{.344}$
& $1.914_{.119}$
& $14.069_{.238}$
& $0.011_{.002}$ \\

\bottomrule
\end{tabular}

%% file: tables/simulation3.tex
\begin{tabular}{@{}llrrrrrrrr@{}}
\toprule
$p$ & Metric & Mean & KNNI & SoftImpute & GAIN & PICA & XGBI & MIWAE & M$^3$ \\
\midrule

16 & Error
& $0.534_{.056}$
& $0.389_{.048}$
& $0.386_{.022}$
& $0.256_{.060}$
& $0.234_{.031}$
& $0.251_{.024}$
& $0.136_{.018}$
& $\mathbf{0.090}_{.009}$ \\
& Runtime
& $0.003_{.000}$
& $0.345_{.003}$
& $0.242_{.002}$
& $1.186_{.014}$
& $4.432_{1.498}$
& $1.525_{.119}$
& $3.600_{.483}$
& $0.003_{.000}$ \\

\addlinespace
32 & Error
& $0.489_{.011}$
& $0.234_{.017}$
& $0.265_{.011}$
& $0.256_{.007}$
& $0.215_{.008}$
& $0.194_{.008}$
& $0.094_{.002}$
& $\mathbf{0.087}_{.010}$ \\
& Runtime
& $0.006_{.002}$
& $0.457_{.057}$
& $0.894_{.318}$
& $1.478_{.035}$
& $7.313_{1.310}$
& $5.206_{1.445}$
& $4.789_{.328}$
& $0.006_{.001}$ \\

\addlinespace
64 & Error
& $0.477_{.054}$
& $0.148_{.019}$
& $0.216_{.002}$
& $0.251_{.009}$
& $0.211_{.027}$
& $0.178_{.021}$
& $0.090_{.010}$
& $\mathbf{0.071}_{.008}$ \\
& Runtime
& $0.006_{.000}$
& $0.852_{.195}$
& $1.216_{.187}$
& $2.333_{.819}$
& $11.756_{.695}$
& $15.788_{.184}$
& $8.959_{.201}$
& $0.018_{.008}$ \\

\addlinespace
128 & Error
& $0.506_{.055}$
& $0.124_{.004}$
& $0.197_{.001}$
& $0.127_{.007}$
& $0.222_{.018}$
& $0.181_{.017}$
& $\mathbf{0.067}_{.002}$
& $0.094_{.003}$ \\
& Runtime
& $0.010_{.000}$
& $1.337_{.009}$
& $1.163_{.332}$
& $2.265_{.050}$
& $25.800_{4.743}$
& $69.038_{2.000}$
& $23.920_{1.630}$
& $0.035_{.005}$ \\

\bottomrule
\end{tabular}

%% file: tables/simulation4.tex
\begin{tabular}{@{}llrrrrrrrr@{}}
\toprule
Scenario & Metric & Mean & KNNI & SoftImpute & GAIN & PICA & XGBI & MIWAE & M$^3$ \\
\midrule

S1 & Error
& $0.492_{.042}$
& $0.383_{.056}$
& $0.437_{.033}$
& $0.426_{.099}$
& $0.281_{.050}$
& $0.312_{.052}$
& $0.362_{.062}$
& $\mathbf{0.209}_{.095}$ \\
& Runtime
& $0.002_{.000}$
& $0.022_{.002}$
& $0.034_{.003}$
& $2.325_{.116}$
& $0.625_{.016}$
& $0.525_{.019}$
& $0.568_{.024}$
& $0.001_{.000}$ \\

\addlinespace
S2 & Error
& $0.508_{.037}$
& $0.313_{.035}$
& $0.318_{.026}$
& $0.337_{.021}$
& $0.253_{.040}$
& $0.268_{.040}$
& $0.180_{.030}$
& $\mathbf{0.177}_{.034}$ \\
& Runtime
& $0.002_{.000}$
& $0.128_{.011}$
& $0.256_{.021}$
& $2.342_{.111}$
& $2.279_{.079}$
& $2.715_{.121}$
& $1.916_{.151}$
& $0.002_{.000}$ \\

\addlinespace
S3 & Error
& $0.471_{.043}$
& $0.215_{.027}$
& $0.235_{.011}$
& $0.259_{.046}$
& $0.213_{.024}$
& $0.208_{.026}$
& $0.115_{.008}$
& $\mathbf{0.110}_{.019}$ \\
& Runtime
& $0.004_{.000}$
& $0.889_{.039}$
& $0.812_{.338}$
& $2.911_{.163}$
& $8.832_{.193}$
& $12.079_{.349}$
& $8.751_{.960}$
& $0.014_{.004}$ \\

\addlinespace
S4 & Error
& $0.492_{.047}$
& $0.175_{.017}$
& $0.200_{.001}$
& $0.110_{.004}$
& $0.215_{.018}$
& $0.200_{.018}$
& $\mathbf{0.083}_{.007}$
& $0.090_{.003}$ \\
& Runtime
& $0.015_{.002}$
& $7.602_{.084}$
& $3.577_{1.536}$
& $3.038_{.095}$
& $33.155_{.576}$
& $52.067_{.365}$
& $29.487_{.558}$
& $0.032_{.002}$ \\

\bottomrule
\end{tabular}

%% file: tables/covariance_ablations.tex
\begin{tabular}{@{}llccccc@{}}
\toprule
Missing & Method & Gaussian & Student-$t_5$ & Mixture & Skewed & Laplace \\
\midrule
20\% & \method{}     & $0.086_{.014}$ & $\mathbf{0.113}_{.032}$ & $0.056_{.008}$ & $\mathbf{0.104}_{.030}$ & $\mathbf{0.095}_{.014}$ \\
     & ConstantMoment & $0.091_{.011}$ & $0.120_{.029}$ & $0.068_{.007}$ & $0.115_{.026}$ & $0.100_{.013}$ \\
     & NoShrink       & $\mathbf{0.085}_{.010}$ & $0.114_{.027}$ & $\mathbf{0.054}_{.005}$ & $0.109_{.019}$ & $\mathbf{0.095}_{.012}$ \\
\midrule
30\% & \method{}     & $\mathbf{0.116}_{.011}$ & $\mathbf{0.150}_{.038}$ & $\mathbf{0.078}_{.007}$ & $\mathbf{0.138}_{.030}$ & $\mathbf{0.127}_{.018}$ \\
     & ConstantMoment & $0.118_{.014}$ & $0.157_{.037}$ & $0.088_{.007}$ & $0.148_{.030}$ & $0.132_{.019}$ \\
     & NoShrink       & $0.117_{.013}$ & $0.151_{.035}$ & $0.082_{.007}$ & $0.139_{.022}$ & $0.129_{.018}$ \\
\midrule
50\% & \method{}     & $\mathbf{0.188}_{.017}$ & $\mathbf{0.246}_{.054}$ & $\mathbf{0.148}_{.018}$ & $\mathbf{0.218}_{.040}$ & $\mathbf{0.212}_{.029}$ \\
     & ConstantMoment & $0.195_{.024}$ & $0.259_{.057}$ & $0.156_{.017}$ & $0.233_{.046}$ & $0.225_{.028}$ \\
     & NoShrink       & $\mathbf{0.188}_{.022}$ & $0.247_{.057}$ & $0.156_{.010}$ & $0.220_{.039}$ & $0.219_{.029}$ \\
\midrule
70\% & \method{}     & $\mathbf{0.346}_{.047}$ & $\mathbf{0.373}_{.074}$ & $\mathbf{0.293}_{.030}$ & $\mathbf{0.385}_{.069}$ & $\mathbf{0.352}_{.054}$ \\
     & ConstantMoment & $0.366_{.048}$ & $0.376_{.074}$ & $0.299_{.036}$ & $0.393_{.066}$ & $0.377_{.043}$ \\
     & NoShrink       & $0.355_{.044}$ & $0.424_{.090}$ & $0.295_{.021}$ & $0.391_{.071}$ & $0.370_{.048}$ \\
\bottomrule
\end{tabular}

%% file: tables/gram_recovery.tex
\begin{tabular}{@{}llrrrrrrrrrrrr@{}}
\toprule
Dataset & mr & Mean & KNNI & SoftImpute & GAIN & PICA & XGBI & MIWAE & Pairwise-PSD & EC-IID & HeteroPCA & DPER & M$^3$ \\
\midrule

ANES96 & 20\%
& $0.227_{.008}$
& $0.135_{.012}$
& $0.205_{.007}$
& $0.192_{.013}$
& $0.189_{.005}$
& $0.191_{.007}$
& $0.210_{.022}$
& $0.054_{.012}$
& $0.073_{.019}$
& $0.743_{.012}$
& $\mathbf{0.053}_{.012}$
& $\mathbf{0.053}_{.013}$ \\
& 30\%
& $0.324_{.013}$
& $0.213_{.020}$
& $0.299_{.013}$
& $0.287_{.020}$
& $0.274_{.019}$
& $0.267_{.014}$
& $0.310_{.007}$
& $0.079_{.012}$
& $0.099_{.016}$
& $0.739_{.028}$
& $0.077_{.011}$
& $\mathbf{0.076}_{.010}$ \\
& 50\%
& $0.486_{.015}$
& $0.329_{.021}$
& $0.453_{.015}$
& $0.443_{.019}$
& $0.438_{.023}$
& $0.401_{.016}$
& $0.486_{.020}$
& $0.117_{.033}$
& $0.156_{.019}$
& $0.753_{.028}$
& $0.115_{.031}$
& $\mathbf{0.111}_{.031}$ \\
& 70\%
& $0.593_{.009}$
& $0.381_{.028}$
& $0.559_{.016}$
& $0.546_{.023}$
& $0.521_{.009}$
& $0.446_{.013}$
& $0.581_{.007}$
& $0.169_{.044}$
& $0.207_{.015}$
& $0.769_{.041}$
& $0.167_{.042}$
& $\mathbf{0.157}_{.033}$ \\

\addlinespace
Fair & 20\%
& $0.276_{.008}$
& $0.133_{.010}$
& $0.139_{.007}$
& $0.207_{.016}$
& $0.133_{.011}$
& $0.148_{.009}$
& $0.163_{.016}$
& $0.051_{.008}$
& $0.131_{.010}$
& $0.533_{.012}$
& $\mathbf{0.048}_{.006}$
& $\mathbf{0.048}_{.006}$ \\
& 30\%
& $0.391_{.012}$
& $0.237_{.019}$
& $0.208_{.011}$
& $0.308_{.022}$
& $0.199_{.010}$
& $0.213_{.007}$
& $0.243_{.009}$
& $0.073_{.015}$
& $0.185_{.016}$
& $0.533_{.013}$
& $0.069_{.013}$
& $\mathbf{0.068}_{.013}$ \\
& 50\%
& $0.602_{.010}$
& $0.434_{.016}$
& $0.369_{.012}$
& $0.518_{.032}$
& $0.340_{.014}$
& $0.347_{.019}$
& $0.423_{.018}$
& $0.114_{.019}$
& $0.313_{.013}$
& $0.542_{.018}$
& $0.108_{.019}$
& $\mathbf{0.107}_{.018}$ \\
& 70\%
& $0.762_{.011}$
& $0.564_{.030}$
& $0.555_{.018}$
& $0.698_{.050}$
& $0.520_{.024}$
& $0.512_{.013}$
& $0.653_{.064}$
& $0.216_{.027}$
& $0.433_{.022}$
& $0.587_{.023}$
& $0.209_{.023}$
& $\mathbf{0.199}_{.026}$ \\

\addlinespace
RandHIE & 20\%
& $0.242_{.022}$
& $0.153_{.026}$
& $0.172_{.024}$
& $0.212_{.018}$
& $0.158_{.011}$
& $0.141_{.016}$
& $0.191_{.019}$
& $0.082_{.019}$
& $0.110_{.013}$
& $0.716_{.015}$
& $\mathbf{0.081}_{.019}$
& $\mathbf{0.081}_{.019}$ \\
& 30\%
& $0.350_{.008}$
& $0.246_{.013}$
& $0.231_{.011}$
& $0.309_{.020}$
& $0.266_{.010}$
& $0.233_{.008}$
& $0.308_{.026}$
& $0.112_{.017}$
& $0.149_{.010}$
& $0.718_{.012}$
& $0.108_{.014}$
& $\mathbf{0.107}_{.014}$ \\
& 50\%
& $0.558_{.014}$
& $0.423_{.014}$
& $0.379_{.020}$
& $0.503_{.024}$
& $0.452_{.027}$
& $0.359_{.037}$
& $0.511_{.011}$
& $0.171_{.017}$
& $0.231_{.021}$
& $0.722_{.017}$
& $0.163_{.022}$
& $\mathbf{0.159}_{.022}$ \\
& 70\%
& $0.729_{.014}$
& $0.559_{.024}$
& $0.576_{.023}$
& $0.679_{.023}$
& $0.625_{.013}$
& $0.610_{.132}$
& $0.685_{.030}$
& $\mathbf{0.274}_{.041}$
& $0.320_{.020}$
& $0.760_{.039}$
& $0.309_{.064}$
& $0.280_{.057}$ \\

\addlinespace
Economics & 20\%
& $0.317_{.029}$
& $0.047_{.012}$
& $0.098_{.015}$
& $0.139_{.021}$
& $0.044_{.010}$
& $0.104_{.014}$
& $0.160_{.026}$
& $0.050_{.013}$
& $0.170_{.018}$
& $0.106_{.025}$
& $\mathbf{0.035}_{.010}$
& $\mathbf{0.035}_{.009}$ \\
& 30\%
& $0.456_{.016}$
& $0.088_{.014}$
& $0.148_{.012}$
& $0.211_{.031}$
& $0.047_{.009}$
& $0.146_{.013}$
& $0.243_{.026}$
& $0.057_{.008}$
& $0.259_{.013}$
& $0.120_{.032}$
& $\mathbf{0.039}_{.011}$
& $0.044_{.012}$ \\
& 50\%
& $0.654_{.023}$
& $0.174_{.020}$
& $0.256_{.025}$
& $0.363_{.066}$
& $0.113_{.034}$
& $0.254_{.015}$
& $0.429_{.006}$
& $0.112_{.019}$
& $0.408_{.028}$
& $0.180_{.055}$
& $\mathbf{0.069}_{.016}$
& $0.082_{.023}$ \\
& 70\%
& $0.774_{.009}$
& $0.211_{.024}$
& $0.327_{.016}$
& $0.506_{.098}$
& $0.128_{.015}$
& $0.293_{.018}$
& $0.553_{.045}$
& $0.149_{.046}$
& $0.570_{.013}$
& $0.317_{.056}$
& $\mathbf{0.087}_{.022}$
& $0.129_{.019}$ \\

\addlinespace
Texas Housing & 20\%
& $0.311_{.029}$
& $0.192_{.035}$
& $0.148_{.008}$
& $0.293_{.028}$
& $0.100_{.005}$
& $0.146_{.019}$
& $0.262_{.039}$
& $0.080_{.034}$
& $0.169_{.035}$
& $0.442_{.018}$
& $0.060_{.021}$
& $\mathbf{0.057}_{.015}$ \\
& 30\%
& $0.419_{.031}$
& $0.302_{.035}$
& $0.213_{.019}$
& $0.391_{.031}$
& $0.148_{.013}$
& $0.204_{.023}$
& $0.345_{.026}$
& $0.102_{.034}$
& $0.220_{.034}$
& $0.453_{.011}$
& $0.074_{.023}$
& $\mathbf{0.071}_{.020}$ \\
& 50\%
& $0.637_{.019}$
& $0.487_{.020}$
& $0.377_{.016}$
& $0.600_{.021}$
& $0.268_{.041}$
& $0.378_{.008}$
& $0.559_{.026}$
& $0.151_{.041}$
& $0.367_{.033}$
& $0.476_{.033}$
& $\mathbf{0.118}_{.027}$
& $\mathbf{0.118}_{.026}$ \\
& 70\%
& $0.786_{.010}$
& $0.582_{.021}$
& $0.531_{.021}$
& $0.764_{.010}$
& $0.401_{.032}$
& $0.550_{.016}$
& $0.713_{.030}$
& $0.242_{.070}$
& $0.510_{.033}$
& $0.584_{.054}$
& $\mathbf{0.202}_{.050}$
& $0.204_{.047}$ \\

\bottomrule
\end{tabular}

%% file: tables/pca_eigen.tex
\begin{tabular}{@{}llrrrrrrrrrrrr@{}}
\toprule
Dataset & mr & Mean & KNNI & SoftImpute & GAIN & PICA & XGBI & MIWAE & Pairwise-PSD & EC-IID & HeteroPCA & PPCA-EM & M$^3$ \\
\midrule

ANES96 & 20\%
& $0.247_{.015}$
& $0.127_{.020}$
& $0.201_{.017}$
& $0.176_{.021}$
& $0.172_{.018}$
& $0.185_{.015}$
& $0.210_{.032}$
& $0.027_{.009}$
& $0.055_{.016}$
& $0.536_{.027}$
& $0.162_{.018}$
& $\mathbf{0.026}_{.009}$ \\
& 30\%
& $0.350_{.016}$
& $0.197_{.028}$
& $0.290_{.020}$
& $0.258_{.042}$
& $0.228_{.025}$
& $0.233_{.017}$
& $0.291_{.006}$
& $0.038_{.021}$
& $0.079_{.025}$
& $0.512_{.065}$
& $0.240_{.026}$
& $\mathbf{0.034}_{.021}$ \\
& 50\%
& $0.520_{.017}$
& $0.330_{.019}$
& $0.439_{.021}$
& $0.395_{.042}$
& $0.375_{.024}$
& $0.317_{.022}$
& $0.450_{.031}$
& $0.051_{.027}$
& $0.126_{.022}$
& $0.540_{.078}$
& $0.363_{.025}$
& $\mathbf{0.044}_{.025}$ \\
& 70\%
& $0.630_{.013}$
& $0.352_{.048}$
& $0.543_{.034}$
& $0.483_{.058}$
& $0.435_{.017}$
& $0.337_{.033}$
& $0.566_{.026}$
& $0.082_{.044}$
& $0.179_{.021}$
& $0.551_{.094}$
& $0.457_{.052}$
& $\mathbf{0.080}_{.033}$ \\

\addlinespace
Fair & 20\%
& $0.293_{.010}$
& $0.122_{.012}$
& $0.097_{.012}$
& $0.197_{.023}$
& $0.085_{.014}$
& $0.119_{.011}$
& $0.144_{.024}$
& $0.017_{.008}$
& $0.118_{.012}$
& $0.213_{.023}$
& $0.112_{.013}$
& $\mathbf{0.013}_{.008}$ \\
& 30\%
& $0.415_{.015}$
& $0.232_{.023}$
& $0.149_{.016}$
& $0.296_{.033}$
& $0.130_{.015}$
& $0.169_{.006}$
& $0.213_{.017}$
& $0.025_{.018}$
& $0.166_{.019}$
& $0.204_{.036}$
& $0.175_{.017}$
& $\mathbf{0.019}_{.007}$ \\
& 50\%
& $0.636_{.012}$
& $0.445_{.020}$
& $0.311_{.017}$
& $0.513_{.054}$
& $0.257_{.026}$
& $0.289_{.030}$
& $0.378_{.035}$
& $0.039_{.016}$
& $0.287_{.014}$
& $0.221_{.036}$
& $0.331_{.031}$
& $\mathbf{0.034}_{.012}$ \\
& 70\%
& $0.795_{.013}$
& $0.569_{.038}$
& $0.507_{.023}$
& $0.687_{.061}$
& $0.446_{.042}$
& $0.458_{.029}$
& $0.599_{.069}$
& $0.075_{.048}$
& $0.398_{.025}$
& $0.276_{.093}$
& $0.491_{.032}$
& $\mathbf{0.062}_{.038}$ \\

\addlinespace
RandHIE & 20\%
& $0.260_{.026}$
& $0.128_{.034}$
& $0.033_{.019}$
& $0.189_{.030}$
& $0.104_{.025}$
& $0.096_{.024}$
& $0.159_{.039}$
& $0.029_{.017}$
& $0.084_{.015}$
& $0.311_{.033}$
& $0.129_{.024}$
& $\mathbf{0.026}_{.018}$ \\
& 30\%
& $0.380_{.012}$
& $0.229_{.033}$
& $0.066_{.015}$
& $0.276_{.032}$
& $0.212_{.009}$
& $0.175_{.018}$
& $0.284_{.044}$
& $0.032_{.021}$
& $0.120_{.011}$
& $0.278_{.080}$
& $0.205_{.019}$
& $\mathbf{0.026}_{.017}$ \\
& 50\%
& $0.599_{.014}$
& $0.427_{.030}$
& $0.248_{.031}$
& $0.458_{.043}$
& $0.400_{.026}$
& $0.284_{.025}$
& $0.469_{.030}$
& $0.067_{.039}$
& $0.207_{.024}$
& $0.248_{.071}$
& $0.382_{.025}$
& $\mathbf{0.047}_{.022}$ \\
& 70\%
& $0.762_{.007}$
& $0.554_{.031}$
& $0.481_{.031}$
& $0.613_{.039}$
& $0.542_{.030}$
& $0.404_{.069}$
& $0.601_{.056}$
& $0.081_{.038}$
& $0.297_{.014}$
& $0.246_{.078}$
& $0.517_{.019}$
& $\mathbf{0.065}_{.049}$ \\

\addlinespace
Economics & 20\%
& $0.310_{.028}$
& $0.040_{.014}$
& $0.094_{.014}$
& $0.132_{.022}$
& $0.036_{.009}$
& $0.103_{.014}$
& $0.155_{.024}$
& $0.021_{.012}$
& $0.144_{.018}$
& $0.041_{.021}$
& $0.019_{.010}$
& $\mathbf{0.017}_{.010}$ \\
& 30\%
& $0.447_{.015}$
& $0.077_{.015}$
& $0.145_{.012}$
& $0.201_{.035}$
& $0.039_{.008}$
& $0.146_{.013}$
& $0.235_{.021}$
& $0.025_{.018}$
& $0.223_{.012}$
& $0.055_{.027}$
& $0.031_{.009}$
& $\mathbf{0.023}_{.014}$ \\
& 50\%
& $0.645_{.022}$
& $0.160_{.021}$
& $0.252_{.022}$
& $0.351_{.073}$
& $0.099_{.031}$
& $0.251_{.013}$
& $0.416_{.006}$
& $0.056_{.023}$
& $0.352_{.025}$
& $0.092_{.063}$
& $0.071_{.021}$
& $\mathbf{0.049}_{.025}$ \\
& 70\%
& $0.766_{.009}$
& $0.191_{.025}$
& $0.322_{.016}$
& $0.484_{.112}$
& $0.104_{.006}$
& $0.291_{.019}$
& $0.543_{.041}$
& $\mathbf{0.068}_{.035}$
& $0.493_{.014}$
& $0.238_{.038}$
& $0.073_{.023}$
& $0.086_{.018}$ \\

\addlinespace
Texas Housing & 20\%
& $0.315_{.029}$
& $0.182_{.033}$
& $0.128_{.011}$
& $0.295_{.028}$
& $0.059_{.010}$
& $0.132_{.023}$
& $0.254_{.036}$
& $0.035_{.035}$
& $0.146_{.033}$
& $0.130_{.045}$
& $0.115_{.019}$
& $\mathbf{0.022}_{.017}$ \\
& 30\%
& $0.427_{.033}$
& $0.276_{.034}$
& $0.187_{.021}$
& $0.394_{.033}$
& $0.092_{.022}$
& $0.188_{.028}$
& $0.345_{.027}$
& $0.051_{.033}$
& $0.183_{.043}$
& $0.107_{.045}$
& $0.151_{.034}$
& $\mathbf{0.025}_{.024}$ \\
& 50\%
& $0.651_{.021}$
& $0.461_{.035}$
& $0.339_{.022}$
& $0.604_{.025}$
& $0.165_{.054}$
& $0.344_{.013}$
& $0.547_{.031}$
& $0.057_{.039}$
& $0.319_{.034}$
& $0.126_{.071}$
& $0.295_{.037}$
& $\mathbf{0.036}_{.021}$ \\
& 70\%
& $0.800_{.010}$
& $0.546_{.039}$
& $0.500_{.025}$
& $0.770_{.013}$
& $0.304_{.050}$
& $0.519_{.015}$
& $0.700_{.043}$
& $0.112_{.061}$
& $0.451_{.031}$
& $0.227_{.132}$
& $0.385_{.034}$
& $\mathbf{0.084}_{.030}$ \\

\bottomrule
\end{tabular}

%% file: tables/pls_singular.tex
\begin{tabular}{@{}llrrrrrrrrr@{}}
\toprule
Dataset & mr & Mean & KNNI & SoftImpute & GAIN & PICA & XGBI & MIWAE & IPW & M$^3$ \\
\midrule

Diamonds & 20\%
& $0.354_{.021}$
& $0.072_{.011}$
& $0.070_{.015}$
& $0.261_{.098}$
& $0.020_{.010}$
& $0.095_{.014}$
& $0.088_{.016}$
& $0.035_{.003}$
& $\mathbf{0.011}_{.006}$ \\
& 30\%
& $0.502_{.024}$
& $0.230_{.016}$
& $0.109_{.016}$
& $0.342_{.113}$
& $0.018_{.015}$
& $0.143_{.017}$
& $0.126_{.012}$
& $0.036_{.003}$
& $\mathbf{0.011}_{.008}$ \\
& 50\%
& $0.752_{.015}$
& $0.423_{.029}$
& $0.236_{.030}$
& $0.556_{.125}$
& $0.066_{.034}$
& $0.271_{.024}$
& $0.242_{.030}$
& $0.057_{.003}$
& $\mathbf{0.030}_{.004}$ \\
& 70\%
& $0.907_{.015}$
& $0.439_{.076}$
& $0.443_{.074}$
& $0.791_{.100}$
& $0.242_{.105}$
& $0.488_{.075}$
& $0.417_{.058}$
& $0.213_{.008}$
& $\mathbf{0.104}_{.035}$ \\

\addlinespace
Breast Cancer & 20\%
& $0.364_{.005}$
& $0.053_{.009}$
& $0.063_{.006}$
& $0.102_{.009}$
& $0.050_{.008}$
& $0.113_{.005}$
& $0.125_{.009}$
& $0.018_{.010}$
& $\mathbf{0.016}_{.006}$ \\
& 30\%
& $0.527_{.008}$
& $0.074_{.005}$
& $0.101_{.006}$
& $0.060_{.008}$
& $0.077_{.010}$
& $0.177_{.007}$
& $0.178_{.017}$
& $0.052_{.013}$
& $\mathbf{0.036}_{.007}$ \\
& 50\%
& $0.767_{.010}$
& $0.257_{.022}$
& $0.213_{.014}$
& $0.106_{.039}$
& $0.220_{.024}$
& $0.311_{.022}$
& $0.286_{.037}$
& $0.192_{.039}$
& $\mathbf{0.084}_{.038}$ \\
& 70\%
& $0.918_{.002}$
& $0.567_{.046}$
& $0.415_{.024}$
& $0.251_{.028}$
& $0.421_{.148}$
& $0.503_{.035}$
& $0.405_{.054}$
& $0.593_{.058}$
& $\mathbf{0.234}_{.034}$ \\

\addlinespace
Gapminder & 20\%
& $0.396_{.054}$
& $0.159_{.021}$
& $0.112_{.028}$
& $0.363_{.031}$
& $0.082_{.033}$
& $0.137_{.027}$
& $0.156_{.110}$
& $0.154_{.018}$
& $\mathbf{0.069}_{.055}$ \\
& 30\%
& $0.552_{.068}$
& $0.173_{.025}$
& $0.130_{.022}$
& $0.492_{.070}$
& $0.129_{.062}$
& $0.191_{.061}$
& $0.247_{.225}$
& $0.155_{.022}$
& $\mathbf{0.083}_{.072}$ \\
& 50\%
& $0.768_{.027}$
& $0.257_{.049}$
& $0.349_{.056}$
& $0.390_{.234}$
& $0.192_{.100}$
& $0.291_{.151}$
& $0.407_{.280}$
& $0.190_{.043}$
& $\mathbf{0.097}_{.010}$ \\
& 70\%
& $0.900_{.015}$
& $0.430_{.079}$
& $0.525_{.048}$
& $0.604_{.126}$
& $0.306_{.139}$
& $0.400_{.105}$
& $0.598_{.280}$
& $0.240_{.057}$
& $\mathbf{0.142}_{.113}$ \\

\addlinespace
Seals & 20\%
& $0.359_{.033}$
& $0.150_{.024}$
& $0.090_{.015}$
& $0.244_{.031}$
& $\mathbf{0.023}_{.012}$
& $0.128_{.014}$
& $0.110_{.022}$
& $0.091_{.010}$
& $0.029_{.007}$ \\
& 30\%
& $0.498_{.016}$
& $0.211_{.024}$
& $0.149_{.009}$
& $0.333_{.031}$
& $0.046_{.000}$
& $0.191_{.018}$
& $0.146_{.050}$
& $0.039_{.019}$
& $\mathbf{0.009}_{.004}$ \\
& 50\%
& $0.748_{.004}$
& $0.299_{.030}$
& $0.317_{.019}$
& $0.553_{.055}$
& $0.166_{.026}$
& $0.355_{.015}$
& $0.332_{.073}$
& $0.177_{.039}$
& $\mathbf{0.033}_{.022}$ \\
& 70\%
& $0.908_{.015}$
& $0.452_{.010}$
& $0.549_{.013}$
& $0.808_{.029}$
& $0.357_{.010}$
& $0.528_{.008}$
& $0.654_{.095}$
& $0.219_{.053}$
& $\mathbf{0.084}_{.008}$ \\

\bottomrule
\end{tabular}

%% file: tables/rs_10.tex
\begin{tabular}{@{}lrrrrrrrrrr@{}}
\toprule
Metric & Mean & KNNI & SoftImpute & GAIN & PICA & XGBI & MIWAE & CoRated & Shrunk & M$^3$ \\
\midrule

NDCG@10
& $\mathbf{72.95}_{1.05}$
& $72.84_{.69}$
& $72.61_{.80}$
& $70.89_{1.11}$
& $68.99_{.76}$
& $72.36_{.79}$
& $72.65_{.57}$
& $71.81_{.53}$
& $72.41_{.34}$
& $72.66_{.38}$ \\

Recall@10
& $33.20_{1.25}$
& $33.63_{1.59}$
& $33.70_{1.04}$
& $31.17_{1.25}$
& $28.67_{2.62}$
& $32.63_{1.76}$
& $32.60_{.75}$
& $32.60_{.60}$
& $33.47_{.98}$
& $\mathbf{33.97}_{1.65}$ \\

MAP@10
& $18.11_{.47}$
& $18.13_{1.49}$
& $18.03_{.94}$
& $16.49_{1.16}$
& $14.15_{1.65}$
& $16.87_{.73}$
& $17.16_{.60}$
& $17.57_{.53}$
& $18.38_{.55}$
& $\mathbf{18.58}_{.78}$ \\

\bottomrule
\end{tabular}

%% file: additional_experiments.tex
\section{Practical Considerations for Applying \method{}}
\label{app:stress-tests}
\label{app:failure-modes}

We examine four factors that should be considered when applying \method{}: short contracted dimensions and limited overlap, weak cross-factor dependence, coordinate heterogeneity, and nonlinear conditional means.

\subsection{Short Contracted Dimensions and Limited Overlap}
\label{app:short-inner}

We generate Gaussian operand matrices of sizes $256\times64$ and $64\times256$ and vary MCAR missingness from $20\%$ to $70\%$ over ten random seeds. Each entry of the $256\times256$ product sums just $64$ terms. Under independent operand masks with missing rates $q_A$ and $q_B$, the expected number of jointly observed coordinates per output pair is $d(1-q_A)(1-q_B)$. Here this decreases from about $41$ at $20\%$ to about $6$ at $70\%$.

\begin{table}[!htbp]
\centering
\caption{Direct multiplication at $(r,d,s)=(256,64,256)$ under Gaussian data and MCAR. Relative Frobenius errors and wall-clock times in seconds are averaged over ten seeds. Standard deviations are shown as subscripts with leading zeros omitted. Bold indicates the lowest mean error at each missing rate.}
\label{tab:short-inner}
\small
\setlength{\tabcolsep}{3pt}
\resizebox{\linewidth}{!}{\input{tables/short_inner}}
\end{table}

Table~\ref{tab:short-inner} shows that \method{} achieves the lowest mean error at $20\%$ and $50\%$ missingness. At $30\%$ missingness, \method{} achieves the second-lowest mean error, while at $70\%$, both MIWAE and KNNI outperform it. These results illustrate the accuracy limitations associated with a short contracted dimension despite favorable computational efficiency.

A short contracted dimension, a high missing rate, or concentrated missingness can reduce overlap. When overlap is zero, the implementation sets the covariance to zero. An entirely unobserved row or column requires an operand-level fallback for its marginal moments. Global structure can be useful in both cases, for example when low-rank factors inform a row with few observed entries. When coordinates are dependent, observations elsewhere along the same pair can also carry information that the term-wise rule does not use.

\subsection{Weak Cross-Factor Dependence}
\label{app:weak-dependence}

We use the Gaussian generator in Appendix~\ref{app:synthetic} with operand dimensions $(r,d,s)=(15,256,16)$, varying the dependence parameter $\rho\in\{0,0.05,0.2,0.4,0.75\}$ while keeping the remaining generation parameters fixed.

Equation~\eqref{eq:covariance-risk} predicts that covariance estimation noise can outweigh the oracle gain under weak dependence. Table~\ref{tab:dependence} shows that Mean has a lower reported mean error at dependence levels $0$ and $0.05$ for all four missing rates. At $70\%$ missingness with zero dependence, the mean errors are $0.247$ for Mean and $0.410$ for \method{}. At levels $0.2$, $0.4$, and $0.75$, the ordering reverses in this experiment. The transition depends on the data and overlap. In particular, the margin at level $0.2$ and $70\%$ missingness is small ($0.318$ versus $0.322$).

\begin{table}[!htbp]
\centering
\caption{Direct-product relative Frobenius error by simulated dependence level and missing rate. Results are averaged over ten seeds. Standard deviations are shown as subscripts with leading zeros omitted. Bold indicates the lower mean error.}
\label{tab:dependence}
\small
\input{tables/dependence}
\end{table}

\subsection{Coordinate Heterogeneity}
\label{app:heterogeneity}

Using the same operand dimensions and Gaussian generator as in Appendix~\ref{app:weak-dependence}, we examine the effect of coordinate-dependent means and variances. The estimator fits one set of moments across the contracted dimension of each row--column pair. To stress-test this assumption, we apply a common coordinate-dependent mean trend to both operands in one experiment and scale their centered entries by a normalized coordinate-dependent factor in another. The perturbation levels are $0$, $0.5$, $1$, and $2$, where zero recovers the unperturbed setting. We use $50\%$ MCAR missingness.

\begin{table}[!htbp]
\centering
\caption{Relative Frobenius error under coordinate-dependent mean shifts and variance heterogeneity at $50\%$ MCAR missingness. Results are averaged over ten seeds. Standard deviations are shown as subscripts with leading zeros omitted. Bold indicates the lower mean error.}
\label{tab:heterogeneity}
\small
\input{tables/coordinate_heterogeneity}
\end{table}

In Table~\ref{tab:heterogeneity}, \method{} has a lower mean error than Mean throughout the tested range. Its error increases from $0.182$ to $0.288$ as the variance perturbation grows. In the mean-shift experiment, the reported relative error falls to $0.133$, while the error of Mean increases to $0.739$. Because the perturbation also changes the complete product and its norm, this decrease should be interpreted in terms of the reported relative metric. The heteroskedastic results illustrate the loss from pooling moments across coordinates with different scales.

\subsection{Nonlinear Conditional Means}
\label{app:nonlinear}

The Gaussian rule can miss dependence that does not appear in the covariance. For example, let $X$ be standard normal and $Y=X^2-1$. Both means and the covariance are zero, so the Gaussian rule predicts zero when only $X$ is observed. The true conditional product is $X(X^2-1)$. In this case, even exact marginal moments and covariance leave an error from the working model.

%% file: tables/short_inner.tex
\begin{tabular}{@{}llrrrrrrrr@{}}
\toprule
Missing & Metric & Mean & KNNI & SoftImpute & GAIN & PICA & XGBI & MIWAE & \method{} \\
\midrule
20\% & Error & $0.267_{.033}$ & $0.141_{.004}$ & $0.138_{.002}$ & $0.170_{.008}$ & $0.145_{.003}$ & $0.160_{.006}$ & $0.132_{.003}$ & $\mathbf{0.130}_{.005}$ \\
 & Time (s) & $0.002_{.000}$ & $0.103_{.009}$ & $0.195_{.040}$ & $2.116_{.687}$ & $3.785_{.326}$ & $18.020_{.880}$ & $2.107_{.504}$ & $0.034_{.005}$ \\
\addlinespace
30\% & Error & $0.361_{.046}$ & $0.185_{.008}$ & $0.185_{.002}$ & $0.256_{.017}$ & $0.198_{.005}$ & $0.214_{.013}$ & $\mathbf{0.170}_{.003}$ & $0.180_{.006}$ \\
 & Time (s) & $0.004_{.004}$ & $0.138_{.048}$ & $0.279_{.105}$ & $2.073_{.532}$ & $4.931_{1.533}$ & $15.700_{.570}$ & $2.358_{1.256}$ & $0.035_{.017}$ \\
\addlinespace
50\% & Error & $0.518_{.064}$ & $0.283_{.016}$ & $0.300_{.005}$ & $0.757_{.069}$ & $0.523_{.136}$ & $0.322_{.022}$ & $0.265_{.009}$ & $\mathbf{0.260}_{.018}$ \\
 & Time (s) & $0.004_{.001}$ & $0.130_{.070}$ & $0.310_{.060}$ & $2.140_{.900}$ & $7.350_{3.560}$ & $11.320_{.480}$ & $1.970_{.470}$ & $0.037_{.014}$ \\
\addlinespace
70\% & Error & $0.651_{.073}$ & $0.439_{.025}$ & $0.487_{.007}$ & $2.792_{.288}$ & $95.245_{83.074}$ & $0.473_{.024}$ & $\mathbf{0.412}_{.021}$ & $0.460_{.043}$ \\
 & Time (s) & $0.004_{.002}$ & $0.210_{.080}$ & $0.360_{.110}$ & $3.420_{1.260}$ & $7.180_{2.180}$ & $7.290_{.340}$ & $2.590_{.790}$ & $0.050_{.022}$ \\
\bottomrule
\end{tabular}

%% file: tables/dependence.tex
\begin{tabular}{@{}llrrrr@{}}
\toprule
 & & \multicolumn{4}{c}{Missing rate} \\
\cmidrule(lr){3-6}
Dependence ($\rho$) & Method & 20\% & 30\% & 50\% & 70\% \\
\midrule
$0$ & Mean & $\mathbf{0.113}_{.020}$ & $\mathbf{0.139}_{.021}$ & $\mathbf{0.187}_{.032}$ & $\mathbf{0.247}_{.043}$ \\
 & \method{} & $0.130_{.026}$ & $0.170_{.033}$ & $0.271_{.056}$ & $0.410_{.090}$ \\
\addlinespace
$0.05$ & Mean & $\mathbf{0.116}_{.021}$ & $\mathbf{0.144}_{.022}$ & $\mathbf{0.193}_{.031}$ & $\mathbf{0.252}_{.041}$ \\
 & \method{} & $0.130_{.026}$ & $0.171_{.033}$ & $0.196_{.055}$ & $0.408_{.087}$ \\
\addlinespace
$0.2$ & Mean & $0.141_{.026}$ & $0.185_{.031}$ & $0.258_{.043}$ & $0.322_{.051}$ \\
 & \method{} & $\mathbf{0.126}_{.023}$ & $\mathbf{0.165}_{.029}$ & $\mathbf{0.250}_{.049}$ & $\mathbf{0.318}_{.078}$ \\
\addlinespace
$0.4$ & Mean & $0.189_{.032}$ & $0.260_{.044}$ & $0.373_{.061}$ & $0.455_{.072}$ \\
 & \method{} & $\mathbf{0.113}_{.017}$ & $\mathbf{0.148}_{.021}$ & $\mathbf{0.237}_{.037}$ & $\mathbf{0.374}_{.065}$ \\
\addlinespace
$0.75$ & Mean & $0.255_{.033}$ & $0.360_{.047}$ & $0.524_{.067}$ & $0.637_{.078}$ \\
 & \method{} & $\mathbf{0.086}_{.009}$ & $\mathbf{0.113}_{.010}$ & $\mathbf{0.190}_{.023}$ & $\mathbf{0.331}_{.047}$ \\
\bottomrule
\end{tabular}

%% file: tables/coordinate_heterogeneity.tex
\begin{tabular}{@{}llrrrr@{}}
\toprule
 & & \multicolumn{4}{c}{Perturbation level} \\
\cmidrule(lr){3-6}
Perturbation & Method & 0 & 0.5 & 1 & 2 \\
\midrule
Mean Shift & Mean & $0.496_{.082}$ & $0.563_{.073}$ & $0.665_{.044}$ & $0.739_{.010}$ \\
 & \method{} & $\mathbf{0.182}_{.024}$ & $\mathbf{0.179}_{.020}$ & $\mathbf{0.162}_{.016}$ & $\mathbf{0.133}_{.013}$ \\
\addlinespace
Heteroskedasticity & Mean & $0.496_{.082}$ & $0.498_{.085}$ & $0.502_{.089}$ & $0.505_{.097}$ \\
 & \method{} & $\mathbf{0.182}_{.024}$ & $\mathbf{0.203}_{.027}$ & $\mathbf{0.238}_{.034}$ & $\mathbf{0.288}_{.045}$ \\
\bottomrule
\end{tabular}